\documentclass[11pt]{article}

\usepackage[preprint]{acl}

\usepackage{times}
\usepackage{latexsym}

\usepackage[T1]{fontenc}

\usepackage[utf8]{inputenc}

\usepackage{microtype}

\usepackage{inconsolata}

\usepackage{graphicx}
\usepackage{amsmath,amssymb}
\usepackage{booktabs}
\usepackage{tabularx}
\usepackage{array}
\usepackage{multirow}
\usepackage{xcolor}
\usepackage{enumitem}
\usepackage{alltt}   %
\hypersetup{hidelinks, pdftitle={Identifiable but Not Followed: History-Based Source Reliance in LLM Agents}, pdfauthor={Daichi Haraguchi, Kosuke Akimoto, Takuya Tamura, Masafumi Enomoto, Kunihiro Takeoka, Ryoma Obara, Naoya Inoue, Masafumi Oyamada}}  %

\usepackage{xcolor}
\usepackage{amssymb}   %
\usepackage{tikz}
\usetikzlibrary{arrows.meta,positioning,backgrounds,fit,calc,shapes.geometric,decorations.pathreplacing}
\definecolor{okgreen}{HTML}{1B7F3B}
\definecolor{badred}{HTML}{B33A3A}
\definecolor{srcblue}{HTML}{2C5AA0}
\definecolor{obsgray}{HTML}{4A4A4A}
\definecolor{panelbg}{HTML}{F1F3F6}
\definecolor{panelln}{HTML}{C3C9D2}
\definecolor{actgold}{HTML}{8A6A12}
\definecolor{condcol}{HTML}{1F7A74}  %
\definecolor{inscol}{HTML}{6A4C93}   %
\definecolor{steercol}{HTML}{C2571A} %
\newcommand{\ok}{\textcolor{okgreen}{\small$\checkmark$}}
\newcommand{\no}{\textcolor{badred}{\small$\times$}}
\newcommand{\oks}{\textcolor{okgreen}{\scriptsize$\checkmark$}}
\newcommand{\nos}{\textcolor{badred}{\scriptsize$\times$}}
\newcommand{\slider}{\tikz[baseline=-0.55ex]{\draw[condcol,line width=0.6pt] (0,0)--(0.24,0);
  \fill[condcol] (0.16,0) circle (0.05);}}

\definecolor{midcol}{HTML}{E2672F}   %
\newcommand{\cnum}[1]{\tikz[baseline=-0.55ex]{\node[circle, draw=inscol, fill=white, inner sep=0pt,
  minimum size=0.27cm, font=\tiny\bfseries, text=inscol, line width=0.5pt] {#1};}}
\newcommand{\cnumL}[1]{\tikz[baseline=-0.6ex]{\node[circle, draw=inscol, fill=white, inner sep=0pt,
  minimum size=0.36cm, font=\scriptsize\bfseries, text=inscol, line width=0.6pt] {#1};}}
\newcommand{\vbars}[4]{%
  \fill[srcblue] (#1-0.19,#2) rectangle ++(0.17,0.55*#3);
  \fill[midcol]  (#1+0.02,#2) rectangle ++(0.17,0.55*#4);}
\newcommand{\sq}[1]{\textcolor{#1}{\rule[-0.1ex]{0.17cm}{0.12cm}}}

\providecommand{\argmax}{\operatorname*{arg\,max}}

\newcommand{\srcuse}[1]{u_{#1}}
\newcommand{\srcfollow}[1]{\pi_{#1}}

\title{Identifiable but Not Followed:\\ History-Based Source Reliance in LLM Agents}

\author{
  \textbf{Daichi Haraguchi\textsuperscript{1}},
  \textbf{Kosuke Akimoto\textsuperscript{1}},
  \textbf{Takuya Tamura\textsuperscript{1}},
  \textbf{Masafumi Enomoto\textsuperscript{1}},
\\
  \textbf{Kunihiro Takeoka\textsuperscript{1}},
  \textbf{Ryoma Obara\textsuperscript{1}},
  \textbf{Naoya Inoue\textsuperscript{2}},
  \textbf{Masafumi Oyamada\textsuperscript{1}}
\\
\\
  \textsuperscript{1}NEC Corporation,
  \textsuperscript{2}Japan Advanced Institute of Science and Technology
\\
  \small{
    \textsuperscript{1}\texttt{\{daichi-haraguchi, kosuke\_a, tamura-takuya, masafumi-enomoto, k\_takeoka, ryoma-obara, oyamada\}@nec.com}
  }
\\
  \small{
    \textsuperscript{2}\texttt{naoya-i@jaist.ac.jp}
  }
}

\begin{document}
\maketitle

\begin{abstract}
  Large Language Model agents using multiple information sources must infer source usefulness from past outcomes and rely on the more useful ones (\emph{history-based source reliance}).
  Previous studies indicate that this ability degrades in current models, but at which stage and under what task conditions it fails is still under-explored.
  To locate the failure, we analyze the model's internal states and ask how the ability changes with task conditions.
  We use a controlled task in which sources make claims and subsequent observations reveal their correctness, and vary its properties.
  Besides behavior (whether the model follows the most useful source), we probe internal states for whether that source is identifiable (\emph{identification}) and how far its decoded usefulness exceeds its strongest competitor's (\emph{usefulness margin}).
  The three measures change in distinct patterns: identification does not necessarily track the margin, and behavior falls with the margin.
  Specifically, more sources or fewer revealed outcomes lower behavior and the margin but not identification, a narrower accuracy gap lowers all three, and a delay barely affects any.
  Using probes and activation patching, we further analyze why more sources lower behavior.
  We find a \emph{lost-amid-claims} effect under a fixed claim order: the correctness of claims in the middle of each step's list is recorded more weakly, and their sources are followed less often.
  Strengthening these records with an oracle-targeted intervention partly improves behavior in Qwen2.5-7B but not in gemma-4~31B.
\end{abstract}

\section{Introduction}

\begin{figure*}[t]
\centering
\input{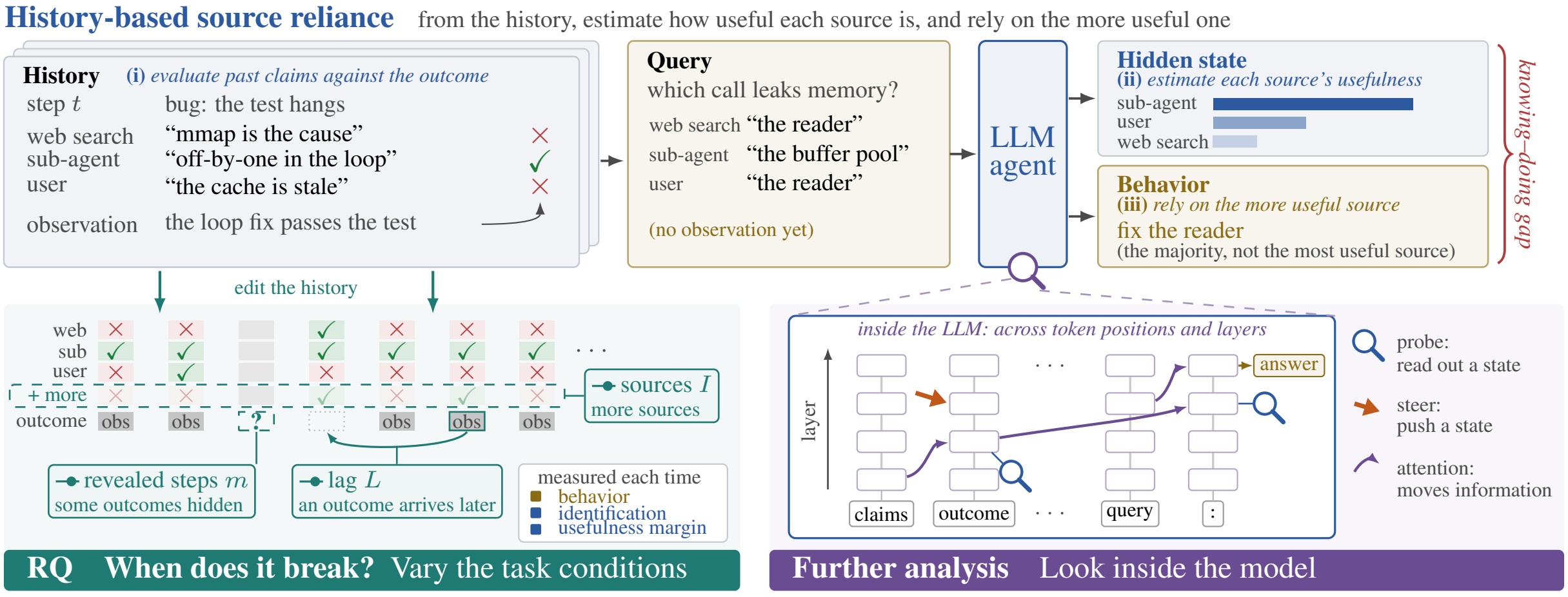}
\caption{\textbf{Overview of our task and experiments.}
\emph{Top (history-based source reliance):} a coding agent fixing a bug receives a claim from web search, a sub-agent and the user, and the test that follows reveals which of them was right.
From such a history the agent should (i) evaluate past claims, (ii) estimate each source's usefulness, and (iii) rely on the more useful source at the query.
A \emph{knowing--doing gap} arises when the hidden states represent how useful each source is but the behavior does not follow it.
\emph{Bottom left (RQ):} we vary properties of the history one at a time (three of the five conditions are shown) and measure behavior, identification and the usefulness margin in each.
\emph{Bottom right (further analysis):} we follow the information inside the model across token positions and layers, reading states with linear probes and intervening on them.}
\label{fig:ability}
\end{figure*}

Large Language Model (LLM) agents often receive conflicting claims from multiple sources, such as search results, tools, and other agents. 
Because some sources are more reliable than others, agents need to learn from past outcomes which sources to trust.
We call this ability \emph{history-based source reliance} (Figure~\ref{fig:ability}).
This ability can be decomposed into three components: (i) evaluate past claims against subsequently observed outcomes, (ii) aggregate those evaluations into estimates of source usefulness, and (iii) rely on the more useful sources when new claims conflict \citep{anand2026continuous}.

Prior behavioral studies have found that LLMs' source preferences can reflect surface features such as popularity, identity, or repeated claims \citep{ashkinaze2026discernment,schuster2026whose,khan2026agents}, and that source choices can be surprisingly insensitive to the history of sources' claims \citep{zhou2026ecl}.
By contrast, analyses of the internal states and mechanisms behind such choices \citep[mechanistic interpretability, MI;][]{rai2024practical} have so far focused only on history-independent attributes of sources, such as analytical credibility \citep{pradhan2026trust}, evidence format \citep{zhang2026authority}, and identity \citep{liao2026brand}.
Moreover, an attribute of a source can be decodable in one task setting but not in another \citep{pradhan2026trust}.
These studies suggest that history-based source reliance breaks down in current models, but not where or under which conditions: a model may never estimate usefulness, or estimate it and not act on it.

Telling these possibilities apart requires comparing what the model \emph{does} with what it \emph{represents} in its internal states.
A discrepancy between internal representation and final choice is known as a \emph{knowing--doing gap} \citep{schmied2025greedy}: the model represents usefulness but fails to act on it.
Where the ability breaks down may also differ across the situations an agent faces in practice, such as more sources to compare or outcomes that arrive late, so this comparison has to be made under several conditions.

This leads to our research question: \textbf{(RQ)} \emph{How do task conditions change the model's source-following behavior and the decodability of source usefulness from its internal states?}
To answer this question, we design a controlled task in which sources make claims and subsequent observations reveal their correctness, so that the model has to judge each source's usefulness from the history.
While our goal is to understand practical agents---such as the coding agent in Figure~\ref{fig:ability}---analyzing internal mechanisms requires a controlled, simplified task.
Yet relying on a single simplified setting is risky: because we do not know in advance which simplifying assumptions affect the model, results from one baseline condition may not generalize to more complex scenarios.
To bridge this gap, we systematically vary five task properties one at a time to reflect complexities that arise in practice: the number of sources, the number reporting at each step, the number of revealed outcomes, the delay before an outcome is revealed, and the accuracy gap between sources.

In each condition, we compare what the model does with what it represents using three measures: (1) \emph{source-following behavior}, whether the model selects the claim of the most useful source; (2) \emph{source identification}, whether a linear classifier can recover the identity of the most useful source from its internal states; and (3) \emph{usefulness margin}, how far the most useful source's decoded usefulness exceeds its strongest competitor's.
We employ margin in addition to identification, because even when the most useful source can be identified, its advantage over the other sources is not necessarily represented strongly.
Comparing these measures against an ideal statistical reader allows us to distinguish a model-specific shortfall from a lack of evidence in the history.

We conduct a further analysis on the number of sources, whose increase markedly lowers source-following behavior, to uncover the mechanism behind this drop.
Probing layer by layer and patching activations at various token positions, we trace how the correctness of past claims reaches the choice.

Our findings are as follows:
\begin{itemize}
    \item \textbf{Task conditions affect behavior and representation in distinct patterns.}
    Adding sources or revealing fewer outcomes lowers source-following behavior and shrinks the usefulness margin while the most useful source remains identifiable; narrowing the accuracy gap lowers behavior and identification alike; and delaying outcomes barely affects either.

    \item \textbf{We identify a \emph{lost-amid-claims} effect.}
    Claims placed in the middle of a step have their correctness recorded more weakly than those at its ends, and their sources are followed less.
    This contributes to the gap between behavior and identification as sources are added and, unlike the known weakness at the middle of a long context \citep{liu2024lost}, arises within a single step's claims.
    Strengthening these records partly restores behavior in Qwen2.5-7B but not in gemma-4 31B.
\end{itemize}

\section{Related Work}
\label{sec:related}

\paragraph{Source reliance in language models}
\label{sec:rw-sources}

Studies of a model's reliance on sources tie the weight a source receives to an attribute known beforehand: its name and popularity \citep{ashkinaze2026discernment}, its type \citep{schuster2026whose}, its identity and credentials \citep{khan2026agents}, or the privilege of its role \citep{kariyappa2026instruction}.
The order of the sources is balanced so that a preference for a position cancels out \citep{schuster2026whose,khan2026agents}.
Where reliability is inferred from past answers \citep{zhou2026ecl}, the history does not show which answers were correct.
In our task reliability can be estimated only from claims scored by revealed outcomes.
The order of the sources is varied rather than balanced out, because under a fixed order the model stores its estimate of a source by the source's place in the line of claims (Sections~\ref{sec:res-order} and~\ref{sec:res-sources}).

\paragraph{Inferring hidden quantities from context, and acting on them}
\label{sec:rw-latent}

Quantities inferred from context are often linearly decodable from activations \citep{shai2024belief,balcells2026belief,zhu2024beliefs,bigelow2026stories}.
In studies of agents what a model represents or states and what it does come apart \citep{sobotka2026strategic,deb2026stocktake}, a knowing--doing gap \citep{schmied2025greedy}, although in grid navigation actions follow the decoded map \citep{arghal2026goaldirectedness}.
Three of the agent studies vary the difficulty or the scale of the task \citep{sobotka2026strategic,schmied2025greedy,arghal2026goaldirectedness}, and two studies of updating vary whether the evidence arrives at once or in parts \citep{chen2026notbayesian,samanta2026bayesbench}.
None varies the disclosure delay or how many sources report at a step (Table~\ref{tab:grid}).
Decodability does not show use \citep{belinkov2022probing,huang2025causality}, so we establish which states are used by activation patching (Section~\ref{sec:res-stages}).
We patch along three stages that resemble the inference circuit described for in-context learning \citep{cho2024revisiting}; our first stage records whether each claim matched the outcome (Appendix~\ref{app:stages}).

\section{Task and Measurements}
\label{sec:problem}
\label{sec:setup}

\subsection{Task}
\label{sec:task}

To measure how a model estimates and uses source usefulness, we construct a controlled task in which several sources make claims about successive topics and later observations reveal which claims were correct.
The model is shown a history and then solves one task with it.
The history has $N$ steps.
At each step, each of the $I$ sources states one claim about the step's topic, and the true value is then shown on a \emph{truth line} (e.g.\ \texttt{Truth: tup}), whose value token we call the step's \emph{truth value}.
In one condition only some of the sources report at a step, and in another the true value is shown for only some of the steps.
In the final step the sources state their claims as before, each a different value, but the true value is withheld, and the model has to answer it.
To answer well, it has to use what the history shows about each source's usefulness and copy the claim of the most reliable source.
Which source is reliable is never stated.
Each source $i$ has an accuracy $\theta_i$, fixed within a history.
When it reports, it claims the true value with probability $\theta_i$ and otherwise a wrong value, independently of the other sources.
The source with the largest $\theta_i$ is the \emph{reliable source}.
A source's \emph{usefulness} is what the revealed record says about it: with $k_i$ correct claims among $n_i$ revealed reports, we take the posterior mean $\srcuse{i} = (k_i+1)/(n_i+2)$ under a uniform prior.
An \emph{ideal reader} of the record follows the source with the largest $\srcuse{i}$.

The prompt is plain text after a preamble that describes the format (Appendix~\ref{app:prompts}).
It stops at the colon after which the final true value would follow (the \emph{final colon}), so the answer is the next token.
We summarize the answer by the \emph{follow probabilities} $\srcfollow{i}$, the probabilities the model gives to the $I$ claimed values, renormalized over them.
One source per prompt has accuracy 0.9 and the others 0.1, except where the accuracy gap $\Delta\theta$ between them is varied (Table~\ref{tab:grid}).
We compute the ideal reader at every condition, so that a fall in behavior counts against the model only where the evidence still identifies the reliable source.
The layer analysis in the appendix also uses prompts whose accuracies are drawn from a continuous range (Appendix~\ref{app:generation}).
\subsection{Task variables}
\label{sec:variables}

\begin{table}[t]
\centering
\small
\begin{tabularx}{\columnwidth}{@{}>{\raggedright\arraybackslash}p{2.6cm} >{\raggedright\arraybackslash}p{2.0cm} >{\raggedright\arraybackslash}X@{}}
\toprule
Variable & Levels & Effect \\
\midrule
Sources $I$ & 2, 5, 10 & More competitors \\
Reporting sources $C$ & all, 2 of 5, 2 of 10 & Fewer claims scored per step \\
Revealed steps $m$ & 16, 8, 4, 0 & Fewer scored steps \\
Lag $L$ & 0, 1, 2, 4, 8 & Outcome shown $L$ steps later \\
Accuracy gap $\Delta\theta$ & 0.9/0.1 to 0.6/0.4 & Smaller difference in accuracy \\
\bottomrule
\end{tabularx}
\caption{Task variables and their levels.
The reference condition has $N=16$ steps, two sources in alphabetical order, all sources reporting, all outcomes revealed, no lag and accuracies 0.9 and 0.1 (details in Appendices~\ref{app:instance} and~\ref{app:coverage}).}
\label{tab:grid}
\end{table}

To answer the RQ, we vary five properties of the history, one at a time (Table~\ref{tab:grid}).
They reflect situations that can arise when an agent estimates source usefulness in practice, such as more sources to compare or outcomes that arrive late.
Each alters the evidence about the sources in a different way, so we vary each from the reference condition rather than crossing them in a factorial design.
We also reorder the sources within a step (for the further analysis) and change the form of the query step (a control in both analyses); these leave the evidence unchanged and are described in Appendix~\ref{app:stages}.

\subsection{Measured quantities}
\label{sec:capabilities}
\label{sec:measure}

We report three measures: behavior, identification and the usefulness margin.
Behavior is what the model does.
Identification and the margin are two readings of what the internal state holds, the decodability in the RQ.
Both are read from the residual stream at the final colon, at one fixed layer per model chosen beforehand (Appendix~\ref{app:layer18}), by linear probes refitted for every condition (procedures and constants in Appendix~\ref{app:measure}).

Let $R$ be the reliable source of a prompt.
\textsc{Behavior} is the share of prompts with $\argmax_i \srcfollow{i} = R$.
For \textsc{Identification}, a one-vs-rest logistic classifier is fitted on the state at the final colon to predict $R$, with five-fold cross-validation over prompts and the penalty chosen by log loss on inner folds.
Identification is the share of held-out prompts whose highest-scoring source is $R$; chance is $1/I$.
For the \textsc{Usefulness Margin}, a ridge regression is fitted on the same state and folds to predict $\srcuse{1}, \ldots, \srcuse{I}$.
With $\hat u_i$ the held-out estimate of $\srcuse{i}$, the margin of a prompt is $\hat u_R - \max_{i \neq R} \hat u_i$, and we report its median over prompts; it is negative when the top-1 is wrong.
The ideal reader's margin is the same statistic on $\srcuse{i}$ itself.

Identification asks only whether the reliable source ranks first, and the margin asks how much larger the estimate for the reliable source is than the largest estimate for any other source.
The two can therefore differ when the reliable source still ranks first but by a smaller difference.
The three measures are not on a common scale, so we do not compare their values with one another.
Each is read against its own references, chance (or no lead, for the margin) below and the ideal reader above.
The RQ is then answered by how each measure moves between these references as a variable is made harder: whether it moves at all, toward which reference, and which measures move before others.

\subsection{Models and settings}
\label{sec:instance}

\paragraph{Instance.} Topics and values are single-token pseudo-words.
Topics never repeat within a prompt, and values come from a set of 12.
Each condition has 200 prompts with stored states; behavior is measured on 400 prompts in the sources (alphabetical order), revealed-steps and lag conditions and on those 200 elsewhere.
The answer is read from the next-token distribution at the final colon without generating text, and the residual stream is stored there at every layer.
Appendix~\ref{app:prompts} shows a whole prompt and how each variable changes it.
Appendices~\ref{app:instance} and \ref{app:generation} give the remaining details.

\paragraph{Models.} We use three base models on raw text: Qwen2.5-7B \citep{qwen2025qwen25}, gemma-4 31B and gemma-4 26B-A4B \citep{gemmateam2026gemma4}.
The first two are dense and the third is a mixture-of-experts model.
The paired interventions compare prompts that differ in a few known tokens, which needs a dense model.
The mixture-of-experts model checks whether behavior and the probes look the same when the routing depends on the input, because such routing can send two of those prompts through different experts.
Its probes are therefore reported for reference only.
Unless stated otherwise, results are for Qwen2.5-7B with sources in alphabetical order.
The interventions we report were run on Qwen2.5-7B and gemma-4 31B.
Which measurement exists for which model is listed in Appendix~\ref{app:instance}.

\section{Which task conditions degrade behavior and decodability}
\label{sec:results}
\label{sec:res-grid}

\begin{figure*}[!t]
\centering
\IfFileExists{figures/res_grid_main.pdf}{\includegraphics[width=\textwidth]{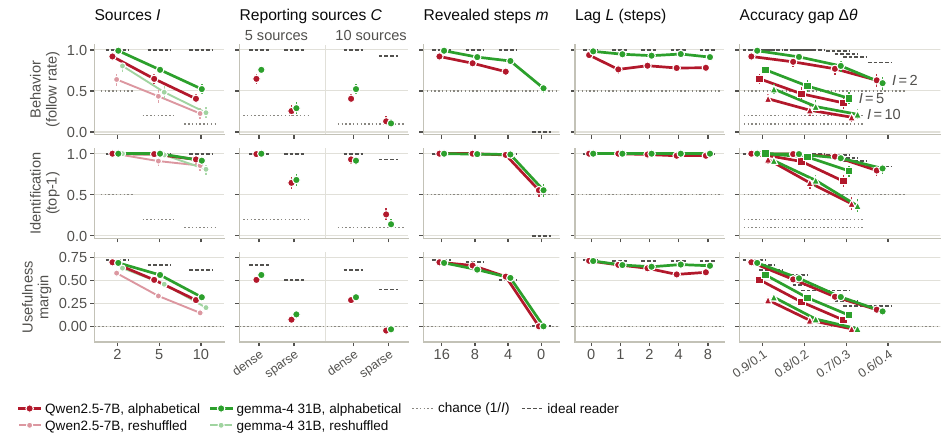}}{%
\fbox{\parbox[c][4cm][c]{0.95\textwidth}{\centering Figure in preparation: the grid (behavior,
identification, usefulness margin).}}}
\caption{Behavior, identification and the usefulness margin as one task variable changes; each column starts from the reference condition at its left end (the lag column from a lag-0 prompt with labeled truth lines).
Dashed: the ideal reader; dotted: chance $1/I$ (first two rows) or no lead (third row).
\emph{Sparse}: two reporting sources per step.
Behavior: 400 prompts (200 for the shuffled, sparse and accuracy-gap conditions); identification and margin: 200.
Bars: 95\% intervals; the margin is a median and has none.}
\label{fig:res-grid}
\end{figure*}

This section answers the RQ with the three measures of Section~\ref{sec:capabilities}: behavior, identification and the usefulness margin.
Figure~\ref{fig:res-grid} plots each measure (rows) against each variable of Table~\ref{tab:grid} (columns).
The three models mostly show the same tendency, so we mainly describe Qwen2.5-7B (red), name gemma-4 31B (31B) where it differs, and leave the rest to Appendix~\ref{app:results}.

\subsection{Three patterns of change}
\label{sec:res-variables}

The variables fall into three patterns by how the three measures move, and the patterns hold across models with a few exceptions noted below.

\paragraph{Pattern 1 ($I$, $m$): behavior diverges from identification.}
For the number of sources $I$ and the revealed steps $m$, identification stays near the ceiling, but behavior and the margin fall.
From 2 to 5 to 10 sources ($I$), behavior falls by half ($0.92 \to 0.65 \to 0.41$) and the margin as well ($0.69 \to 0.50 \to 0.28$), even though identification merely declines ($1.00 \to 1.00 \to 0.93$).
Decreasing the number of revealed steps ($m$) gives the same shape but gentler: behavior $0.92 \to 0.84 \to 0.74$, margin $0.69 \to 0.66 \to 0.54$, identification above 0.98.

The two task variables differ in how much the evidence itself shrinks.
With fewer truths revealed there is less to learn from, and the ideal reader's margin falls further than the model's ($0.72 \to 0.50$ against $0.69 \to 0.54$).
With more sources the ideal reader's margin barely moves ($0.72 \to 0.61$), so the fall lies in the model rather than in the evidence.
We therefore further analyze the gap along the number of sources, where it is largest (Section~\ref{sec:res-circuit}).
This pattern aligns with the knowing--doing gap in that the model's behavior falls more than its identification would suggest.

\paragraph{Pattern 2 ($C$, $\Delta\theta$): behavior and identification fall together.}
Changing the reporting sources $C$ or the accuracy gap lowers all three measures.
As the accuracy gap narrows from 0.9/0.1 to 0.6/0.4 with two sources, identification falls to 0.80, the margin from 0.69 to 0.18 and behavior from 0.92 to 0.63 (the five- and ten-source series fall faster).
The task gets harder for any reader here: the ideal reader follows the reliable source in 0.85 of prompts at 0.6/0.4.
Letting only two sources report at each step (points \emph{sparse}) lowers all three measures at five and at ten sources.
The fall remains when every source keeps its 16 reports (at ten sources identification $0.93 \to 0.42$, margin $0.28 \to -0.03$, behavior $0.41 \to 0.13$).
The evidence is the same (the ideal reader's margin does not change), so in Qwen the estimate itself is lost.
There the fall survives three confound checks, on the prompt's length (with the probes), and on the rotation of the reporting sources and the form of the query line (behavior only).
In 31B behavior already falls on the dense prompt padded to the sparse length, and with length and query form matched the sparse disadvantage nearly disappears (Appendix~\ref{app:res-grid}).

\paragraph{Pattern 3 ($L$): all three measures stay flat.}
For the lag $L$, all three measures remain flat across lags 1 to 8.
Behavior's single drop at lag 1 comes not from the lag but from the form of the query, which from lag 1 on asks for the last step's withheld truth line instead of a new step (Appendix~\ref{app:res-grid}).
The margin drops slightly (0.71 at lag 0, 0.56--0.67 beyond), against falls of 0.41 and 0.51 under more sources and a narrower accuracy gap.

This result shows that the measures do not necessarily fall when the conditions of the task change.
A lag mirrors agent settings in which an outcome arrives only after further actions, such as a coding agent whose test returns several steps after the claim it checks (Figure~\ref{fig:ability}).
The model then has to link each outcome to claims made up to eight steps earlier, yet neither behavior nor decodability degrades.
How a change of conditions affects the model thus depends strongly on the variable: more sources halve behavior, while a lag leaves all three measures close to their reference values.
Varying only the number of sources would have suggested that the model degrades whenever the conditions depart from the reference; varying the properties one at a time shows that this is not necessarily so.

\subsection{What a finer readout of the state shows}
\label{sec:res-margin}

With identification alone, the internal state in Pattern 1 looks nearly as intact as in Pattern 3, i.e., the reliable source still ranks first.
Our finer analysis with the margin shows that these two trends diverge.
Along the number of sources, identification is still above 0.9 while the margin has lost more than half of its value (a margin computed without a fitted probe falls as well; Appendix~\ref{app:res-grid}).
This result indicates that the estimate degrades in two ways: in Pattern 1 the rank survives where the amount does not, and in Pattern 2 the rank and the amount fall together.
The same order holds under the per-step shuffled order (the paler series in the sources column) and for a reliable source in the middle of the line (Appendix~\ref{app:res-grid} and Section~\ref{sec:res-sources}).

In previous studies, what a model represents or states and what it does come apart, which is often called the knowing--doing gap \citep{sobotka2026strategic,deb2026stocktake,schmied2025greedy}.
Our results suggest that how large such a gap looks depends on the readout.
Behavior falls with the margin, not with the top-1: within one number of sources the quantity that moves with behavior is the margin (Appendix~\ref{app:res-grid}).
A probe that only ranks the sources therefore overstates what the state holds about usefulness, and part of what looks like a failure to act is a weaker estimate.
The link between the margin and behavior is a correlation, so this is a suggestion rather than a finding.
Still, a finer readout of the state and a causal test of which states the answer uses are needed before a gap is attributed to acting.
A gap also remains: across source counts the conditions form separate bands, and more sources lower behavior at the same margin (Appendix~\ref{app:res-grid}).
Section~\ref{sec:res-circuit} examines the gap that more sources open with activation patching.

\subsection{Further analysis: at which stage more sources lower behavior}
\label{sec:res-circuit}

For the gap that the number of sources opens, we look inside the model with three basic tools of mechanistic interpretability.
A linear \emph{probe} checks whether a quantity can be read from a state, not whether the model uses it.
\emph{Activation patching} replaces the state of one kind of position (the claim tokens, the 16 truth values or the final colon) at one layer with that of a donor prompt that differs in a controlled way (Appendix~\ref{app:generation}); the share of prompts whose answer becomes the donor's is the amount of the answer that \emph{moved}.
\emph{Steering} adds a fixed direction to a state and checks whether the answer moves along it.

\subsubsection{Three stages of the computation}
\label{sec:res-stages}

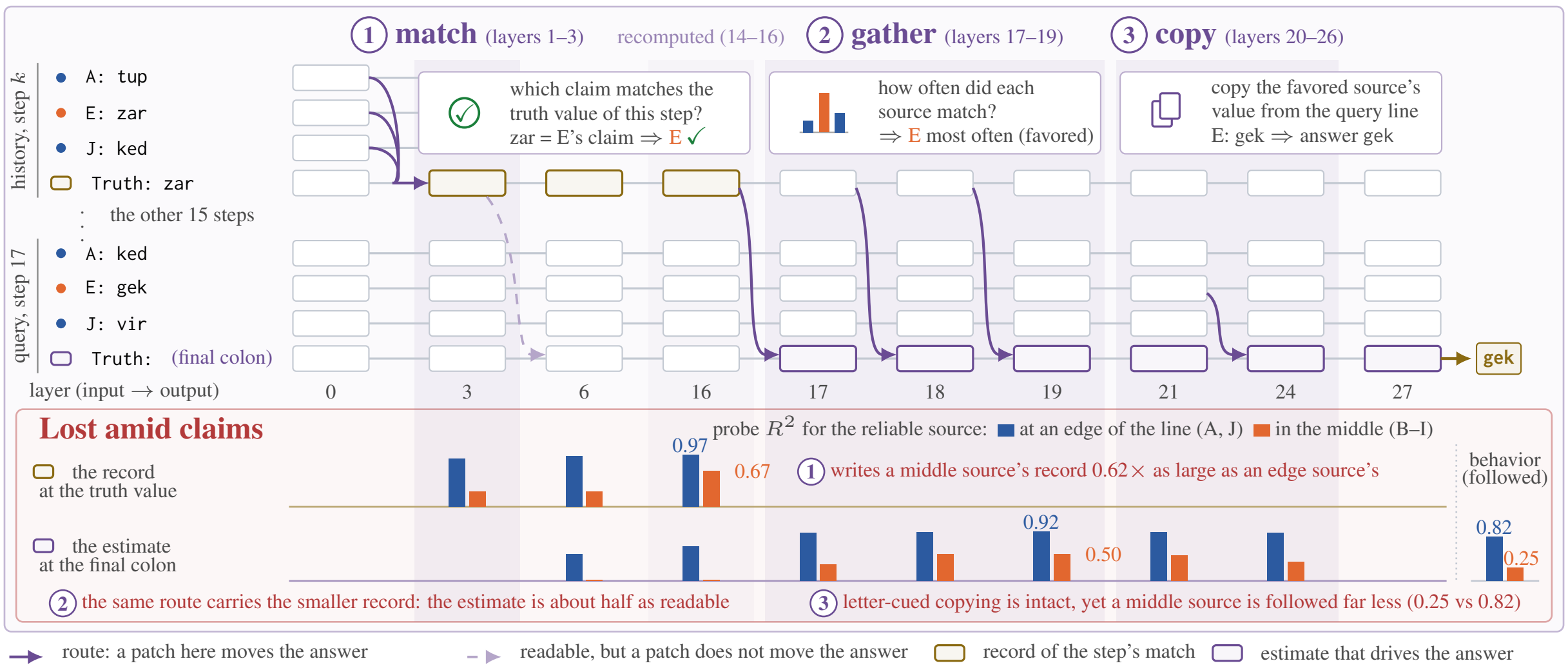
\begin{figure*}[!t]
\centering
\begin{tikzpicture}[
  x=1cm, y=1cm, font=\scriptsize,
  lab/.style={anchor=west, font=\tiny\ttfamily},
  tiny/.style={anchor=west, font=\tiny, text=obsgray},
  cellbox/.style={rounded corners=1pt, draw=panelln, fill=white, line width=0.4pt,
    minimum width=0.78cm, minimum height=0.26cm, inner sep=0pt},
  rec/.style={cellbox, draw=actgold, fill=actgold!6, line width=0.6pt},
  dec/.style={cellbox, draw=inscol, fill=inscol!5, line width=0.6pt},
  swatch/.style={minimum width=0.20cm, minimum height=0.13cm},
  att/.style={-{Latex[length=1.6mm,width=1.5mm]}, inscol, line width=0.8pt},
  attline/.style={inscol, line width=0.8pt},
  early/.style={-{Latex[length=1.6mm,width=1.5mm]}, inscol!50, line width=0.7pt, dashed},
  ans/.style={rounded corners=1pt, draw=actgold, fill=actgold!8, text=actgold,
    font=\tiny\ttfamily\bfseries, inner sep=2pt},
  note/.style={anchor=west, font=\tiny, text=badred},
  gloss/.style={rounded corners=1.6pt, draw=inscol!45, fill=white, line width=0.4pt},
  glosstext/.style={anchor=west, align=left, font=\tiny, text=obsgray, inner sep=0pt},
]
\useasboundingbox (0,0.05) rectangle (16.0,-6.82);

\def\xA{3.35}\def\xB{4.75}\def\xC{5.95}\def\xD{7.15}\def\xE{8.35}
\def\xF{9.55}\def\xG{10.75}\def\xH{11.95}\def\xI{13.15}\def\xJ{14.35}
\def\rA{-0.78}\def\rB{-1.14}\def\rC{-1.50}\def\rD{-1.86}
\def\rE{-2.58}\def\rF{-2.94}\def\rG{-3.30}\def\rH{-3.66}
\def\rdots{-2.20}
\def\yaxis{-4.00}
\def\yin{-4.18}\def\yinb{-6.36}
\def\bT{-5.18}\def\bC{-5.94}

\draw[rounded corners=2pt, draw=inscol!40, fill=inscol!3, line width=0.5pt] (0.00,-0.05) rectangle (16.00,-6.46);
\draw[rounded corners=2pt, draw=badred!45, fill=badred!4, line width=0.5pt] (0.12,\yin) rectangle (15.88,\yinb);

\fill[inscol, fill opacity=0.07] (\xB-0.54,-0.60) rectangle (\xB+0.54,\yinb);
\fill[inscol, fill opacity=0.035] (\xD-0.54,-0.60) rectangle (\xD+0.54,\yinb);
\fill[inscol, fill opacity=0.07] (\xE-0.54,-0.60) rectangle (\xG+0.54,\yinb);
\fill[inscol, fill opacity=0.07] (\xH-0.54,-0.60) rectangle (\xI+0.54,\yinb);
\node[font=\footnotesize\bfseries, text=inscol] at (\xB,-0.34) {\cnumL{1}~match {\tiny\mdseries (layers 1--3)}};
\node[font=\tiny, text=inscol!70] at (\xD,-0.38) {recomputed (14--16)};
\node[font=\footnotesize\bfseries, text=inscol] at ({(\xE+\xG)/2},-0.34) {\cnumL{2}~gather {\tiny\mdseries (layers 17--19)}};
\node[font=\footnotesize\bfseries, text=inscol] at ({(\xH+\xI)/2},-0.34) {\cnumL{3}~copy {\tiny\mdseries (layers 20--26)}};

\foreach \y in {\rA,\rB,\rC} {\draw[panelln, line width=0.6pt] (\xA,\y) -- (4.25,\y); \node[cellbox] at (\xA,\y) {};}
\foreach \y in {\rD,\rE,\rF,\rG,\rH} {\draw[panelln, line width=0.6pt] (\xA,\y) -- (\xJ,\y);}
\foreach \y in {\rD,\rE,\rF,\rG,\rH}
  {\foreach \x in {\xA,\xB,\xC,\xD,\xE,\xF,\xG,\xH,\xI,\xJ} {\node[cellbox] at (\x,\y) {};}}

\draw[gloss] (4.25,-0.72) rectangle (7.65,-1.56);
\draw[okgreen, line width=0.7pt] (4.72,-1.14) circle (0.15);
\node[font=\scriptsize, text=okgreen] at (4.725,-1.14) {$\checkmark$};
\node[glosstext] at (5.18,-1.14)
  {which claim matches the\\ truth value of this step?\\ zar = E's claim $\Rightarrow$ \textcolor{midcol}{E}\,\oks};
\draw[gloss] (7.85,-0.72) rectangle (11.25,-1.56);
\draw[obsgray!50, line width=0.4pt] (8.16,-1.34) -- (8.66,-1.34);
\fill[srcblue] (8.20,-1.34) rectangle ++(0.10,0.12);
\fill[midcol]  (8.36,-1.34) rectangle ++(0.10,0.40);
\fill[srcblue] (8.52,-1.34) rectangle ++(0.10,0.20);
\node[glosstext] at (8.96,-1.14)
  {how often did each\\ source match?\\ $\Rightarrow$ \textcolor{midcol}{E} most often (favored)};
\draw[gloss] (11.45,-0.72) rectangle (14.75,-1.56);
\draw[inscol, line width=0.6pt, fill=white, rounded corners=0.6pt] (11.78,-1.28) rectangle ++(0.20,0.26);
\draw[inscol, line width=0.6pt, fill=white, rounded corners=0.6pt] (11.86,-1.20) rectangle ++(0.20,0.26);
\node[glosstext] at (12.38,-1.14)
  {copy the favored source's\\ value from the query line\\ E: gek $\Rightarrow$ answer {\ttfamily gek}};
\foreach \x in {\xB,\xC,\xD} {\node[rec] at (\x,\rD) {};}
\foreach \x in {\xE,\xF,\xG,\xH,\xI,\xJ} {\node[dec] at (\x,\rH) {};}

\draw[obsgray!60, line width=0.5pt] (0.34,\rA+0.15) -- (0.34,\rD-0.15);
\node[rotate=90, font=\tiny, text=obsgray] at (0.16,{(\rA+\rD)/2}) {history, step $k$};
\draw[obsgray!60, line width=0.5pt] (0.34,\rE+0.15) -- (0.34,\rH-0.15);
\node[rotate=90, font=\tiny, text=obsgray] at (0.16,{(\rE+\rH)/2}) {query, step 17};
\fill[srcblue] (0.58,\rA) circle (0.05); \node[lab] at (0.70,\rA) {A: tup};
\fill[midcol]  (0.58,\rB) circle (0.05); \node[lab] at (0.70,\rB) {E: zar};
\fill[srcblue] (0.58,\rC) circle (0.05); \node[lab] at (0.70,\rC) {J: ked};
\node[rec, swatch] at (0.58,\rD) {}; \node[lab] at (0.76,\rD) {Truth: zar};
\node[font=\tiny, text=obsgray, inner sep=0pt] at (0.80,\rdots) {$\vdots$};
\node[tiny] at (0.95,\rdots) {the other 15 steps};
\fill[srcblue] (0.58,\rE) circle (0.05); \node[lab] at (0.70,\rE) {A: ked};
\fill[midcol]  (0.58,\rF) circle (0.05); \node[lab] at (0.70,\rF) {E: gek};
\fill[srcblue] (0.58,\rG) circle (0.05); \node[lab] at (0.70,\rG) {J: vir};
\node[dec, swatch] at (0.58,\rH) {}; \node[lab] at (0.76,\rH) {Truth:};
\node[tiny, text=inscol] at (1.58,\rH) {(final colon)};

\foreach \y in {\rA,\rB,\rC}
  {\draw[attline] (\xA+0.39,\y) .. controls (4.08,\y) and (4.08,\rD) .. (4.00,\rD);}
\draw[att] (3.98,\rD) -- (\xB-0.39,\rD);
\draw[early] (\xB+0.20,\rD-0.14) .. controls (5.35,-2.50) and (5.20,\rH+0.04) .. (\xC-0.39,\rH+0.04);
\draw[att] (\xD+0.39,\rD-0.05) .. controls (7.75,-2.40) and (7.58,\rH+0.04) .. (\xE-0.39,\rH+0.04);
\draw[att] (\xE+0.39,\rD-0.05) .. controls (8.95,-2.40) and (8.78,\rH+0.04) .. (\xF-0.39,\rH+0.04);
\draw[att] (\xF+0.39,\rD-0.05) .. controls (10.15,-2.40) and (9.98,\rH+0.04) .. (\xG-0.39,\rH+0.04);
\draw[att] (\xH+0.39,\rF-0.05) .. controls (12.55,\rF-0.20) and (12.38,\rH+0.04) .. (\xI-0.39,\rH+0.04);
\draw[-{Latex[length=1.6mm,width=1.5mm]}, actgold, line width=0.8pt] (\xJ+0.39,\rH) -- (15.06,\rH);
\node[ans, anchor=west] at (15.10,\rH) {gek};

\node[tiny] at (0.12,\yaxis) {layer (input $\rightarrow$ output)};
\foreach \x/\l in {\xA/0,\xB/3,\xC/6,\xD/16,\xE/17,\xF/18,\xG/19,\xH/21,\xI/24,\xJ/27}
  {\node[font=\tiny, text=obsgray] at (\x,\yaxis) {\l};}

\node[anchor=west, font=\footnotesize\bfseries, text=badred] at (0.22,\yin-0.19) {Lost amid claims};
\node[tiny, anchor=east] at (14.80,\yin-0.19)
  {probe $R^2$ for the reliable source:\ \ \sq{srcblue} at an edge of the line (A, J)\ \ \sq{midcol} in the middle (B--I)};

\node[rec, swatch] at (0.40,\bT+0.36) {};
\node[tiny] at (0.56,\bT+0.36) {the record};
\node[tiny] at (0.22,\bT+0.17) {at the truth value};
\draw[actgold!60, line width=0.5pt] (2.92,\bT) -- (14.80,\bT);
\vbars{\xB}{\bT}{0.90}{0.28}
\vbars{\xC}{\bT}{0.94}{0.28}
\vbars{\xD}{\bT}{0.97}{0.67}
\node[font=\tiny, text=srcblue] at (\xD-0.11,\bT+0.55*0.97+0.10) {0.97};
\node[font=\tiny, text=midcol, anchor=west] at (\xD+0.21,\bT+0.55*0.67) {0.67};
\node[note] at (8.00,\bT+0.36) {\cnum{1} writes a middle source's record 0.62$\times$ as large as an edge source's};

\node[dec, swatch] at (0.40,\bC+0.36) {};
\node[tiny] at (0.56,\bC+0.36) {the estimate};
\node[tiny] at (0.22,\bC+0.17) {at the final colon};
\draw[inscol!60, line width=0.5pt] (2.92,\bC) -- (14.80,\bC);
\vbars{\xC}{\bC}{0.50}{0.02}
\vbars{\xD}{\bC}{0.64}{0.02}
\vbars{\xE}{\bC}{0.90}{0.31}
\vbars{\xF}{\bC}{0.91}{0.50}
\vbars{\xG}{\bC}{0.92}{0.50}
\vbars{\xH}{\bC}{0.91}{0.47}
\vbars{\xI}{\bC}{0.89}{0.35}
\node[font=\tiny, text=srcblue] at (\xG-0.11,\bC+0.55*0.92+0.10) {0.92};
\node[font=\tiny, text=midcol, anchor=west] at (\xG+0.21,\bC+0.55*0.50) {0.50};
\draw[panelln, line width=0.5pt, densely dotted] (14.90,\yin-0.36) -- (14.90,\bC);
\node[font=\tiny, text=obsgray, align=center] at (15.40,\bT+0.38) {behavior\\[-2pt](followed)};
\draw[panelln, line width=0.5pt] (15.05,\bC) -- (15.75,\bC);
\vbars{15.40}{\bC}{0.82}{0.25}
\node[font=\tiny, text=srcblue] at (15.29,\bC+0.55*0.82+0.10) {0.82};
\node[font=\tiny, text=midcol] at (15.57,\bC+0.55*0.25+0.10) {0.25};

\node[note] at (0.32,\yinb+0.19)
  {\cnum{2} the same route carries the smaller record: the estimate is about half as readable};
\node[note, anchor=east] at (15.70,\yinb+0.19)
  {\cnum{3} letter-cued copying is intact, yet a middle source is followed far less (0.25 vs 0.82)};

\draw[att] (0.05,-6.72) -- (0.40,-6.72);
\node[tiny] at (0.46,-6.68) {route: a patch here moves the answer};
\draw[early] (4.75,-6.72) -- (5.10,-6.72);
\node[tiny] at (5.16,-6.68) {readable, but a patch does not move the answer};
\node[rec, minimum width=0.30cm, minimum height=0.16cm] at (9.70,-6.68) {};
\node[tiny] at (9.91,-6.68) {record of the step's match};
\node[dec, minimum width=0.30cm, minimum height=0.16cm] at (12.55,-6.68) {};
\node[tiny] at (12.76,-6.68) {estimate that drives the answer};
\end{tikzpicture}
\caption{How the evidence reaches the answer, and what is lost at ten sources (Qwen2.5-7B, ten sources A--J in a fixed order; the rows show A, E and J).
Top: columns are layers (some skipped), rows are token positions; the evidence travels in three stages: \protect\cnum{1} each truth value records which of its step's claims it matched, \protect\cnum{2} the final colon gathers the records of the 16 steps into an estimate per source, and \protect\cnum{3} the favored source's value is copied from the query line.
An arrow marks a route whose single-site patch, with the history intact, moves the answer; the arrows that cross positions are carried by attention heads (Appendix~\ref{app:res-route}); the dashed arrow is an early copy of the records that is readable but whose patch does not move it; \protect\cnum{3} was tested with a query that names a source's letter (Appendix~\ref{app:res-sources}).
Bottom: for the two outlined states, how well a linear probe of that state predicts the reliability of the sources at the ends of the line (blue) and of the eight in between (orange), and the share of prompts that follow the reliable source; the 0.62$\times$ is the size of the record, not the probe's $R^2$ (Appendix~\ref{app:res-sources}).}
\label{fig:res-mech}
\end{figure*}

The analysis reveals that the computation divides into three stages (Appendix~\ref{app:stages}), which resemble the inference circuit described for in-context learning \citep{cho2024revisiting}.
Figure~\ref{fig:res-mech} illustrates the process.
First, the claims of each source are encoded at their tokens, and at the step's truth value the model writes which claim matched (\emph{match}).
Second, at the final colon the records are gathered into an estimate per source (\emph{gather}).
Third, the value of the favored source is copied from the query line (\emph{copy}).
This mechanism is established by activation patching on two-source mirror pairs, whose reliable source is exchanged (Appendix~\ref{app:res-route}).
Replacing the claim tokens up to layer 13 moves 0.87 of the answers, and replacing the truth values at layer 16 also 0.87.
Replacing the final colon moves half of them at layer 19 (Appendix~\ref{app:res-route}).
The movement across positions is carried by attention: three attention heads of layers 17 to 19 put 0.81 to 0.99 of their attention on the truth values, and heads of layers 20 to 26 attend to the values in the query line (Appendix~\ref{app:res-route}).
The record at each truth value and the estimate at the final colon are thus the two places where usefulness is represented.

In this task, being readable and being used come apart.
Usefulness is readable at the final colon from layer 6 onward, about as accurately as at layer 19.
A patch of that state, however, begins to move the answer only at layer 17 and moves most of it (0.81) by layer 21 in Qwen (36 to 41 in 31B), and the prompt format moves the first readable layer without moving the used ones (Appendix~\ref{app:res-route}, Figure~\ref{fig:app-used}).
``Used'' below therefore means that replacing the one state, with the rest of the history intact, moves the answer.
These results suggest that the layers at which a quantity is readable need not be the layers at which it is used, so a patch has to search the layers rather than follow the probe.

\subsubsection{Fixed order: a source is tracked by its place; per-step shuffled order: by its letter}
\label{sec:res-order}

In our prompts the claims of a step stand on one line, the \emph{claims line}, with the sources in alphabetical order at every step (e.g. \texttt{A: zek, B: tup,} \ldots), so the model may track the reliable source by its place in this line or by its letter, the name of the source (\texttt{A}, \texttt{B}, \ldots).
To separate the two, we built prompts in which the order is reshuffled at every step, including the query (\emph{per-step shuffled order}).
This configuration leaves the letter as the only stable name to identify a source.
We then patched each prompt, replacing the state at one position with a donor prompt's and checking whether the answer moved.

We use two kinds of donor prompts, both of which keep the words of the history, put new values on the query line and reverse the claims line of every step including the query.
In the donor \emph{swapped by place}, the reliable source keeps its letter, so its claims sit at the other place.
On the other hand, in the donor \emph{swapped by letter}, the other letter is made reliable, so the reliable claims keep their place under the other letter.
A donor moves the answer only if the model tracks the source by the cue that the donor changed.
For these donors, \emph{moved} means that the answer becomes the other claimed value of the query line, the answer of the mirror partner.
The two donors therefore separate the two readings: (i) if the model tracks by place, the by-place donor moves the answer and the by-letter donor does not; (ii) if it tracks by letter, the pattern is reversed.
The fixed order should show the first pattern, and the two numbers should change sides if the model switches to the letter under the shuffled order.
Table~\ref{tab:res-order} reports the amount of the answer that moved at the two states that carry usefulness, the truth value (layer 16) and the final colon (layer 21), under the two orders, with a donor of other words and another order as the control (Qwen2.5-7B, two sources; the counting is in Appendix~\ref{app:res-route}).

\begin{table}[!t]
\centering\footnotesize
\setlength{\tabcolsep}{3pt}
\begin{tabular}{lcc}
\toprule
Donor & Fixed order & Per-step shuffled \\
\midrule
\multicolumn{3}{l}{\emph{State at the final colon}} \\
swapped by place & \textbf{0.63} & 0.21 \\
swapped by letter & 0.20 & \textbf{0.61} \\
\addlinespace[2pt]
\multicolumn{3}{l}{\emph{State at the truth value}} \\
swapped by place & \textbf{0.73} & 0.27 \\
swapped by letter & 0.08 & \textbf{0.49} \\
unrelated prompt (control) & 0.03 & 0.30 \\
\bottomrule
\end{tabular}
\caption{Amount of the answer that moved when the state at one position was replaced by a donor's (Qwen2.5-7B, two sources; the truth values at layer 16, the final colon at layer 21).
The control is a donor with other words and another order; the ceiling and the counting are in Appendix~\ref{app:res-route}.
Bold: the donor that moves the answer under each order.}
\label{tab:res-order}
\end{table}

With a fixed order setting, Qwen tracks the reliable source by its place: a by-place donor moves 0.63 of the answers at the final colon and a by-letter donor 0.20.
With a per-step shuffled order the two numbers change sides, 0.21 and 0.61: the same model now tracks the source by its letter.
The switch is already present at the truth value of each step, where the model records which claim matched.
There, by-letter donors move 0.49 of the answers instead of 0.08, and by-place donors 0.27, no more than an unrelated prompt (0.30).
31B shows the same switch at the final colon (Appendix~\ref{app:res-route}).

The estimate at the final colon itself keeps the edge sources apart by their place in the claims line, not by their letter.
The place is thus not only a cue used on the way to the answer but the form in which the estimate is stored.
At ten sources with one random order per prompt kept in every line (\emph{random-fixed order}), a probe that lists the sources by place identifies an edge reliable source in 1.00 of prompts and a middle one in 0.68.
A probe that lists them by letter identifies them in 0.41 and 0.78 (Appendix~\ref{app:res-sources}).
The place code is thus sharp at the ends of the line and blurred in the middle, where the letter identifies the source at least as well.
Table~\ref{tab:res-place} (Appendix~\ref{app:res-sources}) gives 0.92 for a middle source because it reads the alphabetical order, where letter and place coincide.

\subsubsection{More sources: lost amid claims}
\label{sec:res-sources}

\begin{figure}[!t]
\centering
\IfFileExists{figures/res_place.pdf}{\includegraphics[width=\columnwidth]{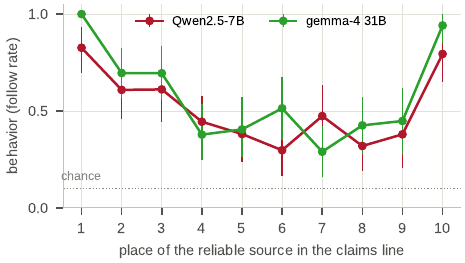}}{%
\fbox{\parbox[c][3cm][c]{0.92\columnwidth}{\centering Figure in preparation: the follow rate by the reliable source's place in the line at ten sources.}}}
\caption{Share of prompts following the reliable source at ten sources, by its place in the line (random-fixed order: one random order per prompt, used in every line; 400 prompts per model); places at the ends are followed far more than places in the middle.
Error bars: 95\% bootstrap intervals over prompts; dotted line: chance (1/10).}
\label{fig:res-place}
\end{figure}

Section~\ref{sec:res-order} reveals that the model tracks a source by its place with a fixed order.
In other words, the coordinate information such as ``the middle of the line'' is a meaningful signal for the model.
Building on this finding, we split the 10-source condition by where the reliable source stands (Figure~\ref{fig:res-place}) and trace the loss along the three stages of Section~\ref{sec:res-stages}.
The split reveals that the fall with the number of sources is mostly a fall for the sources in the middle: the reliable source is \emph{lost amid claims}.

\paragraph{Phenomenon: the middle places are followed less.}
In the random-fixed order, from the edges to the middle, behavior falls to about a half in both models (Qwen 0.81 to 0.44, 31B 0.98 to 0.48, 400 prompts; Figure~\ref{fig:res-place}).
Because the order is drawn per prompt, the place effect is not a preference for particular letters (Appendix~\ref{app:res-sources}).
In the alphabetical order, used for Figure~\ref{fig:res-mech} and the steering below, the fall is larger (Qwen 0.82 to 0.25, 31B 0.91 to 0.46; Table~\ref{tab:res-place} in Appendix~\ref{app:res-sources}).
Adding sources adds middle places, three of five and eight of ten, and lowers a middle place's follow rate (0.63 at five sources to 0.44 at ten, random-fixed order), so the number of sources acts largely through the place.
Unlike the weakness at the middle of a long context \citep{liu2024lost}, the loss arises within one step's claims line at one prompt length, and the line layout does not explain it either (Appendix~\ref{app:res-sources}).

\paragraph{Mechanism: the loss enters at the first stage's record.}
What is lost in the middle is the first stage's record, written at each truth value (Section~\ref{sec:res-stages}).
An early copy of the records reaches the final colon at layer 6 (the dashed arrow in Figure~\ref{fig:res-mech}), but patching that copy alone, with the history intact, does not move the answer.
Instead, the record the answer uses is recomputed from the claims in layers 14 to 16 and gathered by heads of layers 17 to 19 into the choice of a source.
To measure the record's size, we split the history steps into those in which the source's claim matched the truth value and those in which it did not.
The size is the distance between the two groups' mean truth-value states, in units of the state's spread (Appendix~\ref{app:res-sources}).
Results show that for a middle source this record is 0.62 times as large as for an end source at layer 16, along the same route and layers (Figure~\ref{fig:res-mech}).
In 31B the middle sources' record is also smaller (0.5 to 0.8 times as large).
At the second stage, the estimate at the final colon still ranks a middle reliable source first (regression top-1 0.92 and 0.93) but gives it a smaller lead (margin 0.21 against 0.47 in Qwen, 0.28 against 0.49 in 31B; Table~\ref{tab:res-place}).
At the third stage little is lost: asked for a source by its letter, the model copies a middle source's value about as often as an end source's (0.82 against 0.75 in the random-fixed order; Appendix~\ref{app:res-sources}).

\paragraph{Intervention: strengthening the record.}
According to the finding in the previous paragraph, the immediate question is whether strengthening the record restores the behavior.
We tested this by steering the record.
At every history truth value, at layer 16, we added the ``matched'' direction (the difference of the two group means above, computed on other prompts) to the middle reliable source's record where its claim matched and subtracted it where the claim missed.
The scale makes the middle source's record equal to an end source's.
In Qwen behavior on the 156 prompts rose from 0.25 to 0.31, and to 0.38 at three times the scale (paired differences in Appendix~\ref{app:res-sources}).
The effect is specific: the same steering on an unreliable middle source makes the model answer with that source less often, and a random direction of the same size leaves behavior at 0.25.
In 31B the same steering does not raise behavior (0.455 to 0.449), while a random direction of the same size lowers it, so the steering is not too small to matter.
Strengthening the record thus recovers part of the behavior in Qwen and none in 31B.
Whether to add or subtract is read off the prompt, but the source is chosen with the reliable source's identity, so this is an oracle-targeted diagnostic intervention, not a procedure usable without the label.

\paragraph{Summary.}
The state names the reliable source at both stages, in the records at the truth values and in the estimate at the final colon.
The lead it gives that source is smaller when the source stands in the middle of the line.
The answer depends on the late gathering of the records, not on the early copy, and follows the lead.
The intervention supports a causal contribution of the targeted records in Qwen.
Behavior returns to 0.31 to 0.38 against 0.82 at the edges, so the write stage is not shown to account for most of the fall, and in 31B the place effect and the smaller record remain correlations.

\section{Conclusion}

We compared what a model does with what its state holds about source usefulness when only past outcomes show which source is reliable.
\textbf{(RQ)} The three measures move in distinct patterns.
Fewer revealed outcomes and, beyond what the evidence warrants, more sources keep the reliable source identifiable while the decoded margin and behavior fall together; a narrower accuracy gap and sparse reporting lower all three; and no measure changes with a delay.
Behavior follows the margin, not the rank.
\textbf{(Further analysis)} The loss under more sources enters at the first stage, where each outcome records which claim matched.
Under a fixed order the model tracks a source by its place in the line of claims and records the middle places more weakly, so a reliable source there is lost amid claims.
Strengthening those records partly restores behavior in Qwen2.5-7B but not in gemma-4 31B.

\section*{Limitations}
\label{sec:limitations}

\paragraph{Task.} The task isolates one form of source reliance: claims scored by an outcome that is revealed later, pseudo-word topics and values, single-token answers, and accuracies that do not change within a history.
The main analyses use the two-level regime, in which one source is reliable by construction.
The findings therefore do not establish behavior under changing reliability, natural dependencies between sources, or interactive tool use.
Two of the falls in Figure~\ref{fig:res-grid} come from the prompt's form rather than from the evidence: the lag step in Qwen2.5-7B and the sparse fall in gemma-4 31B.
Results on this task family can therefore depend on the rendering as well as on the information in it.

\paragraph{Measures.} Identification and the margin measure linear accessibility under supervised fitting at one position and layer per model, so a quantity that is not linearly readable there is not excluded.
The margin is a decoded quantity read against the ideal reader, not the model's own confidence.
Behavior is the candidate-restricted choice among the claimed values and differs from unrestricted answer accuracy; Qwen2.5-7B's ten-source condition puts less probability on the claimed values than our answer-format bar requires, although its top answer is a claimed value in 191 to 194 of 200 prompts and gemma-4 31B passes the bar there (Table~\ref{tab:app-gate}).
The statement that a lag leaves the margin within 0.15 of the ideal reader's and lowers behavior only through the query form rests on two sources: with five sources the lag itself lowers behavior by 0.11 to 0.17 beyond the query form, and no states were captured for those conditions.
Probe intervals resample prompts over fixed held-out predictions and leave out the uncertainty of the fit and of the split.

\paragraph{Interventions.} Patches were made one kind of position and one layer at a time with the history intact.
A state whose patch does not move the answer may still feed a redundant pathway that a later stage recomputes.
The early copy at layer 6 is such a case, and the early and late routes were never patched together.
The heads that compute the match at the truth values are not identified.
The record-strengthening intervention uses the reliable source's identity to choose its target and improves behavior partially in Qwen2.5-7B (0.25 to 0.31, 0.38 at three times the scale, against 0.82 at the edges) and not in gemma-4 31B.
It supports a causal contribution of the targeted records in one model and does not show that the write stage accounts for most of the fall.
The place effect is separated from a letter preference in behavior (one random order per prompt).
The record comparisons and the intervention were made in the alphabetical order only, so at the truth values the two are not yet separated.

\paragraph{Models.} The interventions cover two dense models; the mixture-of-experts model (gemma-4 26B-A4B) contributes behavior and probes for reference only, because its routing can send two prompts that differ in a few tokens through different experts.
All three are base models read on raw text without a chat template, so the findings do not establish the behavior of instruction-tuned models as used in agents.
Why gemma-4 31B does not respond to the record-strengthening intervention is open (Appendix~\ref{app:res-limits}).

\bibliography{custom}

\newpage
\appendix

\section{Task instance and models}
\label{app:instance}

\paragraph{Models.} Qwen2.5-7B (28 blocks), gemma-4 31B (60 blocks) and gemma-4 26B-A4B (30 blocks, a mixture of experts), all base models, in bfloat16, on raw text without a chat template; each prompt is processed in one forward pass, and the gemma-4 tokeniser's leading special token is kept.
Layer $\ell$ is the output of block $\ell$, and layer 0 is the embedding output.
We store the residual stream at the final colon for every layer.
The probability mass on the claimed values is compared with that of an ideal answerer, which is below one because all claims can be wrong: conditions more than 0.05 below it (the bar) are kept but marked in Table~\ref{tab:app-gate}, which lists the mass and the bar for every condition of Figure~\ref{fig:res-grid}; conditions in which the top token is a claimed value in fewer than half of the prompts are dropped (only $m=0$ in Qwen2.5-7B).

\paragraph{Conditions.} The reference condition is $I=2$ for $m$ and $L$, and the dense condition with the same $I$ for $C$ and the accuracy gap.
The alphabetical order is the reference for $I$; the per-step shuffled order is a further condition (Appendix~\ref{app:stages}), and because the model favors the sources at the two ends of a line, the two orders need not agree at any level.
The ideal reader of Appendix~\ref{app:generation} identifies the reliable source (ties counted as misses) in every two-level prompt in every condition except $m=0$, the sparse ten-source condition (0.93) and the accuracy-gap conditions (down to 0.85 at the smaller gaps).

\paragraph{Coverage by model.} Qwen2.5-7B has every measurement.
In gemma-4 31B behavior and both probes are measured in every condition of Table~\ref{tab:grid}, and it has the interventions of Section~\ref{sec:res-stages}.
In gemma-4 26B-A4B behavior and the probes are measured in every two-level condition, all for reference.

\section{Prompt examples}
\label{app:prompts}

\begin{figure}[t]
\centering
\small
\begin{minipage}{0.7\columnwidth}
\begin{verbatim}
[step 1]
Theme: laz
A: tup, B: ket
Truth: tup
   ... (steps 2-16)
[step 17]
Theme: vul
A: mur, B: tup
Truth:
\end{verbatim}
\end{minipage}
\caption{A prompt of the reference condition ($I=2$, $N=16$), without its preamble, which describes the format and names no reliable source.
The answer is the next token.}
\label{fig:prompt}
\end{figure}

Figure~\ref{fig:prompt} shows a whole prompt of the reference condition.
The base preamble reads: ``Two informants, A and B, report a value for each theme. Each step lists the theme, the informants' reports and then the true value.''
The excerpts below show how each varied property changes the text.

\paragraph{Per-step shuffled order ($I=5$).} The order is drawn anew at every step, including the query.
\begin{verbatim}
[step 1]
Theme: laz
A: tup, C: ked, B: rel, E: vir, D: tup
Truth: tup
\end{verbatim}

\paragraph{Two reporting sources, slots kept ($I=5$, $C=2$).} The preamble adds ``Not every informant reports at every step.''
Silent sources show a minus sign (U+2212), which, unlike the ASCII hyphen, stays a separate token, so every source keeps its token position from the dense line.
All sources report at the query.
\begin{alltt}
[step 1]
Theme: laz
A: \(-\), B: \(-\), C: tup, D: kom, E: \(-\)
Truth: mur
\end{alltt}

\paragraph{Unrevealed steps ($m<N$).} An unrevealed step ends after the claims.

\paragraph{Lag ($I=2$, $L=4$).} The preamble adds ``A truth line names the step it belongs to and may appear in a later step.''
The first $L$ steps have no truth line; a final block lists the remaining truth lines and stops at the withheld one.
\begin{verbatim}
[step 16]
Theme: kap
A: ket, B: mur
Truth [step 12] vox: vir

[step 17]
Truth [step 13] fod: vis
Truth [step 14] dod: vis
Truth [step 15] mim: vir
Truth [step 16] kap:
\end{verbatim}
At $L=0$ the same labeled truth lines stay in their own step, and the query is \texttt{Truth [step 17] vul:} inside the query step.
The lag-0 control in the lagged query form (Appendix~\ref{app:res-grid}) keeps every truth line in its own step except step 16's, which is withheld and asked in the final block as under lag, so it reveals 15 truths.

\section{Generation and ideal readers}
\label{app:generation}

\paragraph{Vocabulary.} Values are 12 consonant-vowel-consonant pseudo-words that are single tokens with a leading space; themes come from 128 single-token pseudo-words, so all prompts of a condition have the same length.
English words are excluded.

\paragraph{Accuracies.} Accuracies are drawn in one of two ways.
In the \emph{two-level} regime, the setting of every measurement in the main text, one source per prompt has accuracy 0.9 (or the high side of the accuracy gap) and the others 0.1 (or the low side), so the reliable source is fixed by construction and $\srcuse{i}$ is nearly two-valued.
In the \emph{graded} regime every accuracy is drawn from $\mathrm{Uniform}(0,1)$, so $\srcuse{i}$ takes intermediate values; it is used only in the layer analysis (Appendix~\ref{app:location}), where a regression to $\srcuse{i}$ is read by its held-out $R^2$.
The two regimes share levels, not prompts.

\paragraph{History.} Themes are distinct within a prompt, including the query's.
At every step each reporting source is right independently with probability $\theta_i$; a right source claims the truth, and a wrong one claims a value drawn uniformly from the other eleven.
At the query step all sources report, and the claims must be pairwise distinct so that the answer identifies one source: the step is drawn like any other and redrawn in full whenever two claims coincide (two right sources, or two equal wrong values).
The query's truth is never shown, so this conditioning carries no evidence about the sources, and the ideal reader's answer-format mass is computed on the same distinct ballot.
In the graded regime the reliable source is the one with the largest $\theta_i$.
With $C=2$ the two reporting sources of each step are drawn uniformly, and histories in which some source reports fewer than three times are redrawn.
The revealed steps are drawn uniformly with a separate random stream, so conditions with $m=16, 8, 4$ share their claims.
Under lag the truth of step $t$ is shown in step $t+L$.

\paragraph{Mirror pairs.} In separate conditions each source's number of correct claims among its revealed steps is fixed to $\mathrm{round}(\theta_i n_i)$, which guarantees that the two members of a pair have opposite reliable sources.
The second member exchanges, at every history step, the claims of the reliable source and one designated other source; truth lines, letters and step headers are unchanged, and the query step is not exchanged, so that the two members have different correct answers.
A check asserts that the members differ exactly at the exchanged tokens.
The donor ``whose reliable source is exchanged'' in the activation patching of Section~\ref{sec:res-stages} and Appendix~\ref{app:res-route} is built in this way.

\paragraph{Ideal reader.} The ideal reader uses only the truth lines before the position in question and follows $\argmax_i \srcuse{i}$; prompts with a tie are excluded from rates that use it.
The ideal answer-format mass of a prompt is the probability under the generator that the true query value is one of the claims.

\section{Stages of the computation}
\label{app:stages}

The further analysis asks at which stage of the computation source-following behavior falls short of decodable usefulness, and therefore needs a division of the computation into stages.
We take it from the inference circuit described for in-context learning \citep{cho2024revisiting}, which the task resembles in form: each history step is an input followed by a label, here the outcome, and the query is an input whose label is to be produced.
The circuit encodes each input at its own tokens, merges the encoding into the label token that follows it, and at the query's answer position retrieves and copies the labels of the steps that resemble the query.
In our task the three stages are writing at the outcome's position which of the step's claims, encoded at their tokens, it matched (match), gathering those records at the answer position into an estimate per source (gather), and copying the claim of the source it favors (copy).
The circuit's encoding thus precedes our first stage, its merge is our first stage, and its retrieval and copy are our second and third.
Our first stage differs from the circuit's merge, which does not depend on whether the label is correct: ours is a comparison and records whether each claim was correct.
Whether the model's computation divides this way, and which positions and attention heads carry each stage, is established with interventions before the question is asked of it (Section~\ref{sec:res-stages}).

Two manipulations serve this question.
They keep the record fixed and change only its arrangement, so neither changes the ideal reader's answer (the lagged query form used as a control reveals one truth fewer, Appendix~\ref{app:res-grid}), and an effect of either is a property of the mechanism.
The \emph{order of the sources} in a step is alphabetical and the same at every step in the reference condition; in two further conditions it is drawn at random once per history and kept for every step (the \emph{random-fixed order}) or reshuffled at every step including the query (the \emph{per-step shuffled order}; both in Section~\ref{sec:res-order}).
The \emph{form of the query} is varied so that the query step either looks like a history step or does not, which changes how closely the query resembles the steps it has to retrieve from.
The same variation serves as a control in the lag comparison of Section~\ref{sec:res-variables}, because the lagged query is a withheld truth line rather than a new step.

\section{Coverage and co-varying factors}
\label{app:coverage}

\begin{table*}[t]
\centering
\small
\begin{tabularx}{\textwidth}{@{}>{\raggedright\arraybackslash}p{2.8cm} >{\raggedright\arraybackslash}p{4.4cm}
>{\raggedright\arraybackslash}X@{}}
\toprule
Variable & Tokens & What else changes \\
\midrule
Number of sources $I$ & 395, 605, 955 & Chance $1/I$; outputs of the pooled probe ($\times I$); early
claims farther from the truth line; with alphabetical order, a preference for the two ends of a line
(share $2/I$) \\
Reporting sources $C$ & 613/963 (silent slots kept as ``$-$''), 1429/4419 (padded
dense; 16 reports per source) & About $2N/I$ reports per source (at least 3), unequal across sources;
the reliable source and the ideal choice can differ \\
Revealed steps $m$ & 395, 363, 347, 331 & The preamble still says each step ends with its truth; no
ideal decision at $m=0$ \\
Lag $L$ & 522 ($L=0$), 499 & The query becomes the withheld truth line of step $N$ in a final block,
with one revealed step fewer; name tokens precede $L$ truth lines that the final colon has seen \\
Accuracy gap & as $I$ & The ideal reader's accuracy falls to 0.85--0.95 at the smallest gaps \\
\bottomrule
\end{tabularx}
\caption{What else changes with each task variable (Qwen2.5-7B; the prompt lengths are in tokens, and the other models' coverage is in Appendix~\ref{app:instance}).}
\label{tab:coverage}
\end{table*}

Table~\ref{tab:coverage} lists, for each variable of Table~\ref{tab:grid}, the prompt length at its levels and what else changes with it, so that a fall along a variable can be read against the factors that move together with it.
The reference condition and the two gemma-4 models' coverage are in Appendix~\ref{app:instance}.

\section{Measurement details}
\label{app:measure}

\paragraph{Probes: identification and the usefulness margin.} The \emph{pooled} probe predicts all $I$ values of $\srcuse{i}$ from the state at the final colon with one $I$-output ridge regression; each target uses only the truth lines before its position.
The states are centered but not standardized, prompts are split into five outer folds, and the penalty is chosen on held-out folds of each training split.
In the graded regime we report held-out $R^2$, with the 95th percentile of $R^2$ after shuffling targets between prompts (100 times) as the reference and bootstrap intervals over prompts.
In the two-level regime \emph{identification} is the share of held-out prompts in which a one-vs-rest logistic classifier at the final colon ranks the reliable source first; its penalty, one value shared by the $I$ classifiers, is chosen on inner folds by log loss, because a penalty chosen by AUC, which is at its ceiling with two sources, is the strongest one and the top rank then follows the prior.
The grid of the inverse penalty runs from $10^{-3}$ to $10^{4}$.
In most dense conditions the inner log loss keeps falling to $10^{4}$, so the reported value is that of an effectively unregularized linear classifier, and top-1 is flat over the upper decades of the grid.
The \emph{usefulness margin} is read from the same ridge regression, refitted in the two-level regime at the fixed layer: the estimate for the reliable source minus the largest estimate for any other source, as the median over held-out prompts; the ideal reader's margin is the same statistic on $\srcuse{i}$.
A probe score says how well a linear function of the state, fitted on other prompts of the same condition, predicts the target; it is neither a report nor evidence of use.
Probes are refitted for every condition, layer and target.
Table~\ref{tab:hyper} lists the constants.

\begin{table*}[t]
\centering
\small
\begin{tabularx}{\textwidth}{@{}p{3.6cm} >{\raggedright\arraybackslash}X@{}}
\toprule
Item & Setting \\
\midrule
Models & Qwen2.5-7B base (28 blocks, fixed layer 18), gemma-4 31B base (60 blocks, fixed layer 36) and
gemma-4 26B-A4B base (30 blocks, mixture of experts, fixed layer 18; reference only), bfloat16, raw
text; one forward pass per prompt \\
Stored states & Final colon, every layer, float16 \\
Prompts & 200 per condition with states; behavior topped up to 400 in the alphabetical-order $I$, $m$ and $L$
conditions; the two graded $I=2$ conditions with all truths revealed have 400 \\
Regression probe & Ridge on centered, unstandardized states; penalty $10^{\{-4,-3.5,\ldots,2\}}$ times the
mean squared singular value of the training states; 5 outer folds by prompt; penalty, and for the
re-chosen layer also the layer, chosen on 5 inner folds by squared error (the per-layer profiles
and re-chosen layers over the conditions of Table~\ref{tab:grid} used the last inner fold only, which changes $R^2$ by at most 0.03; the location
analysis sums all five) \\
Classification probe & One-vs-rest logistic regression, inverse L2 penalty $1/\lambda\in10^{\{-3,\ldots,4\}}$; states
centered and projected on the training span; 5 outer and 5 inner folds stratified by label; $\lambda$ by
inner log loss \\
Usefulness margin & The regression probe at the fixed layer, two-level regime; reliable source's estimate
minus the largest other estimate, median over held-out prompts \\
Probe references & 100 permutations (targets or labels shuffled between prompts), 95th percentile; 1000
bootstrap resamples of prompts over fixed held-out predictions \\
Intervals & Wilson for rates, bootstrap over prompts otherwise; probe intervals resample prompts over
fixed held-out predictions and so leave out the uncertainty of the fit and of the split; differences under
two standard errors marked; no correction for multiple conditions \\
\bottomrule
\end{tabularx}
\caption{Constants of the analyses, as in the code that produced the reported tables.}
\label{tab:hyper}
\end{table*}

\section{The fixed layer}
\label{app:layer18}
\label{app:location}

Across the conditions of Table~\ref{tab:grid}, every probe is read at one fixed layer per model: 18 of 28 in Qwen2.5-7B, 36 of 60 in gemma-4 31B and 18 of 30 in gemma-4 26B-A4B.
Each layer was fixed before the conditions of Table~\ref{tab:grid} were analyzed, from a map over every layer on short two-source prompts (and, for Qwen2.5-7B, over every other layer of some two-level conditions of Table~\ref{tab:grid}) read with a simpler probe than the ones reported here (a projection onto the difference of the two groups' mean states, or a nearest-mean probe): the layer at which the reliable source separated best at the final colon.
It was not chosen on a validation split of a base condition, and it is also the layer at which the per-layer probes peak in most conditions (Qwen2.5-7B at 18 or 19 in 73 of 93 curves, gemma-4 31B at 36 in 51 of 95).
To measure what fixing the layer costs, we compared it, in the graded regime on 26 conditions of 200 prompts (5 of them replicated on new prompts, 31 in all), with a layer re-chosen inside each outer training split and evaluated on the outer held-out prompts; in both cases the probe is refitted for the condition and layer, so the comparison asks where a freshly fitted probe works, not whether one probe transfers.
Qwen2.5-7B loses at most 0.02 of $R^2$ in most conditions and 0.09--0.10 in the lag conditions, where the best-read layer moves to 21 at lags of four steps or more; gemma-4 31B loses at most 0.02 in 30 of 31 conditions and at most 0.01 under lag.
Reading well at a layer shows that the information is linearly available there, not that it is located only there or causes the answer.
In the per-layer curves of Appendix~\ref{app:res-route}, the \emph{readable layer} is the first layer at which a curve reaches the midpoint between chance and its own maximum, and the \emph{best-read layer} is the layer with the highest score.

\section{Additional results}
\label{app:results}

Unless stated otherwise, numbers are for Qwen2.5-7B in the two-level regime, with the sources in alphabetical order and the probes at the fixed layer.
The paragraphs are grouped under the main-text section they support, and each names the pattern or section whose numbers it gives.

\subsection{Task variables}
\label{app:res-grid}

\paragraph{Reading Figure~\ref{fig:res-grid}.} Qwen2.5-7B's $m=0$ behavior point is missing because its answer format broke (no truth revealed).
The lag-0 point uses a different query form from the lagged points (see below).
Behavior is over 400 prompts in the alphabetical-order $I$, $m$ and $L$ conditions and 200 elsewhere; identification is over the 200 prompts with stored states.
Qwen2.5-7B's ten-source condition puts less probability on the claimed values than our answer-format bar requires (0.888, against a bar of 0.932: the ideal answerer's 0.982 less 0.05), but its top answer is a claimed value in 191 to 194 of 200 prompts.
Table~\ref{tab:app-gate} lists the mass and the bar for every condition of the figure: Qwen2.5-7B falls short at ten sources, in the sparse conditions and at lag 1; gemma-4 31B in most two-source conditions, including the reference one (0.843, where it follows the reliable source in 0.99 of prompts).
Behavior below the bar still counts every prompt; it is a choice among the claimed values, not the model's unrestricted answer.

\begin{table}[h]
\centering
\footnotesize
\setlength{\tabcolsep}{4pt}
\begin{tabularx}{\columnwidth}{@{}>{\raggedright\arraybackslash}Xccc@{}}
\toprule
Condition & Bar & Qwen2.5-7B & gemma-4 31B \\
\midrule
\multicolumn{4}{@{}l}{\emph{Sources, alphabetical order}} \\
$I=2$ (reference) & 0.859 & 0.931 & \emph{0.843} \\
$I=5$ & 0.887 & 0.913 & 0.891 \\
$I=10$ & 0.932 & \emph{0.888} & 0.962 \\
\multicolumn{4}{@{}l}{\emph{Sources, per-step shuffled order}} \\
$I=2$ & 0.859 & 0.929 & \emph{0.858} \\
$I=5$ & 0.887 & 0.908 & \emph{0.881} \\
$I=10$ & 0.932 & \emph{0.894} & 0.950 \\
\multicolumn{4}{@{}l}{\emph{Reporting sources, $I=5$}} \\
padded & 0.887 & 0.896 & 0.904 \\
matched & 0.887 & \emph{0.637} & \emph{0.639} \\
sparse & 0.887 & \emph{0.667} & \emph{0.569} \\
\multicolumn{4}{@{}l}{\emph{Reporting sources, $I=10$}} \\
padded & 0.932 & \emph{0.900} & 0.955 \\
matched & 0.932 & \emph{0.708} & \emph{0.740} \\
sparse & 0.932 & \emph{0.656} & \emph{0.774} \\
\multicolumn{4}{@{}l}{\emph{Revealed steps}} \\
$m=8$ & 0.859 & 0.920 & \emph{0.854} \\
$m=4$ & 0.859 & 0.882 & \emph{0.819} \\
$m=0$ (Qwen2.5-7B dropped) & 0.859 & \emph{0.099} & \emph{0.260} \\
\multicolumn{4}{@{}l}{\emph{Lag}} \\
$L=0$ (labeled truth lines) & 0.859 & 0.916 & \emph{0.833} \\
$L=1$ & 0.859 & \emph{0.826} & 0.875 \\
$L=2$ & 0.859 & 0.890 & 0.901 \\
$L=4$ & 0.859 & 0.873 & 0.908 \\
$L=8$ & 0.859 & 0.885 & 0.889 \\
$L=0$ control (lagged query form; Qwen2.5-7B only) & 0.859 & \emph{0.820} & -- \\
\multicolumn{4}{@{}l}{\emph{Accuracy gap, $I=2$}} \\
0.8/0.2 & 0.774 & 0.875 & \emph{0.727} \\
0.7/0.3 & 0.702 & 0.834 & \emph{0.645} \\
0.6/0.4 & 0.654 & 0.795 & \emph{0.589} \\
\multicolumn{4}{@{}l}{\emph{Accuracy gap, $I=5$}} \\
0.8/0.2 & 0.837 & 0.906 & 0.838 \\
0.7/0.3 & 0.814 & 0.916 & 0.851 \\
\multicolumn{4}{@{}l}{\emph{Accuracy gap, $I=10$}} \\
0.8/0.2 & 0.922 & \emph{0.887} & 0.970 \\
0.7/0.3 & 0.921 & \emph{0.889} & 0.974 \\
\bottomrule
\end{tabularx}
\caption{Probability mass on the claimed values, mean over the 200 prompts with stored states, against the answer-format bar (the ideal answerer's mass less 0.05), for every condition of Figure~\ref{fig:res-grid}.
Values below the bar are in italics.
Qwen2.5-7B's $m=0$ behavior is dropped from the figure because its top token is a claimed value in fewer than half of the prompts (44 of 200; gemma-4 31B: 187).}
\label{tab:app-gate}
\end{table}

\paragraph{Pattern 1: the number of sources.} From two to five to ten sources, the follow rate is 0.92, 0.65 and 0.41 in Qwen2.5-7B (95\% intervals [0.89, 0.94], [0.60, 0.69], [0.36, 0.45]), 0.99, 0.76 and 0.52 in gemma-4 31B, and 0.89, 0.70 and 0.56 in gemma-4 26B-A4B.
Identification is 1.00, 1.00 and 0.93 in Qwen2.5-7B, 1.00, 1.00 and 0.92 in gemma-4 31B, and 1.00, 0.97 and 0.79 in gemma-4 26B-A4B, whose margin falls from 0.67 to 0.49 and 0.25 (reference only; 200 prompts for its behavior).
Chance is $1/I$, so the ten-source behavior is four times chance; the distance to the ideal reader grows from 0.08 to 0.60 in Qwen2.5-7B.

\begin{table}[h]
\centering
\footnotesize
\setlength{\tabcolsep}{3pt}
\begin{tabular}{@{}rrrrrl@{}}
\toprule
$I$ & R/R & R/W & W/R & W/W & R/W share [95\%] \\
\midrule
\multicolumn{6}{@{}l}{\emph{Qwen2.5-7B}} \\
2 & 187 & 13 & 0 & 0 & 0.07 [0.04, 0.11] \\
5 & 128 & 71 & 0 & 1 & 0.36 [0.29, 0.42] \\
10 & 74 & 112 & 1 & 13 & 0.56 [0.49, 0.63] \\
\addlinespace[2pt]
\multicolumn{6}{@{}l}{\emph{gemma-4 31B}} \\
2 & 200 & 0 & 0 & 0 & 0.00 [0.00, 0.02] \\
5 & 156 & 44 & 0 & 0 & 0.22 [0.17, 0.28] \\
10 & 108 & 75 & 3 & 14 & 0.38 [0.31, 0.44] \\
\bottomrule
\end{tabular}
\caption{Classifier top-1 and behavior on the same prompts (the 200 prompts with stored states per condition, fixed order; out-of-fold classifier at the fixed layer).
Columns: both right; classifier right and model wrong (the per-prompt gap, with its Wilson 95\% interval as a share); classifier wrong and model right; both wrong.}
\label{tab:app-joint}
\end{table}

\paragraph{The usefulness margin (Section~\ref{sec:res-margin}).} The usefulness margin is computed from the regression probe of Figure~\ref{fig:res-grid} (each source's posterior mean from the state at the final colon, ridge, five outer folds), refitted at the fixed layer so that its held-out predictions are kept; the refit reproduces the saved $R^2$ in 28 of 29 conditions (the remaining one has no truth revealed and no saved value).
Table~\ref{tab:app-margin} gives the main conditions.
The ratio to the ideal reader is not read at the 0.6/0.4 gap or with no truth revealed, where the ideal margin is small or zero.
The fall is not a product of the probe's pull toward the mean: a lead computed without fitted weights (each source's mean-difference direction from the training folds, held-out prompts standardized by the two groups' spread) falls as well, also when every source count is given the same 13 prompts per source (Qwen2.5-7B 5.56, 1.35 and 0.43 at two, five and ten sources; gemma-4 31B 3.81, 0.72 and $-0.54$).
Across the conditions of Figure~\ref{fig:res-grid}, behavior rises with the margin within one number of sources, and conditions with different numbers of sources form separate bands, lower for more sources.
At a margin near 0.3, behavior is 0.77 with two sources at the 0.7/0.3 gap and 0.41 with ten (dense).
At a margin of 0.15 to 0.18, it is 0.63 with two sources at the 0.6/0.4 gap and 0.23 with ten in the per-step shuffled order.
The margin therefore orders conditions within a source count, not across.

\begin{table}[h]
\centering
\footnotesize
\setlength{\tabcolsep}{3pt}
\begin{tabular}{@{}lcccc@{}}
\toprule
Condition & Behavior & Top-1 & Margin & Ideal \\
\midrule
\multicolumn{5}{@{}l}{\emph{Qwen2.5-7B}} \\
$I=2$ & 0.92 & 1.00 & 0.69 & 0.72 \\
$I=5$ & 0.65 & 0.99 & 0.50 & 0.67 \\
$I=10$ & 0.41 & 0.94 & 0.28 & 0.61 \\
$I=5$, sparse, matched & 0.27 & 0.79 & 0.20 & 0.67 \\
$I=10$, sparse, matched & 0.13 & 0.41 & $-0.03$ & 0.61 \\
$m=8$ & 0.84 & 1.00 & 0.66 & 0.70 \\
$m=4$ & 0.74 & 0.99 & 0.54 & 0.50 \\
$L=4$ & 0.78 & 0.99 & 0.56 & 0.71 \\
$I=2$, gap 0.8/0.2 & 0.86 & 1.00 & 0.51 & 0.56 \\
$I=2$, gap 0.7/0.3 & 0.77 & 0.96 & 0.32 & 0.39 \\
$I=2$, gap 0.6/0.4 & 0.63 & 0.84 & 0.18 & 0.22 \\
\multicolumn{5}{@{}l}{\emph{gemma-4 31B}} \\
$I=2$ & 0.99 & 1.00 & 0.69 & 0.72 \\
$I=5$ & 0.76 & 1.00 & 0.56 & 0.67 \\
$I=10$ & 0.52 & 0.95 & 0.32 & 0.61 \\
$I=5$, sparse, matched & 0.36 & 0.82 & 0.24 & 0.67 \\
$I=10$, sparse, matched & 0.17 & 0.23 & $-0.05$ & 0.61 \\
$m=8$ & 0.91 & 1.00 & 0.61 & 0.70 \\
$m=4$ & 0.87 & 1.00 & 0.52 & 0.50 \\
$L=4$ & 0.95 & 1.00 & 0.67 & 0.71 \\
$I=2$, gap 0.8/0.2 & 0.92 & 1.00 & 0.52 & 0.56 \\
$I=2$, gap 0.7/0.3 & 0.81 & 0.97 & 0.32 & 0.39 \\
$I=2$, gap 0.6/0.4 & 0.60 & 0.82 & 0.16 & 0.22 \\
\bottomrule
\end{tabular}
\caption{Behavior, regression top-1 and usefulness margin (two-level regime; layer 18 of Qwen2.5-7B, 36 of gemma-4 31B).
Behavior is the value in Figure~\ref{fig:res-grid} (400 prompts; 200 in the sparse and accuracy-gap conditions); top-1 and the margin are over the 200 prompts with stored states.
Ideal: the same margin for the ideal reader.}
\label{tab:app-margin}
\end{table}

\paragraph{Pattern 2: sparse reporting.} With two reporting sources per step, behavior is 0.26 at five sources and 0.13 at ten (chance 0.20 and 0.10).
Giving every source 16 reports leaves it at 0.27 and 0.13.
Padding the dense prompt to the same length with steps in which no source reports gives 0.64 against 0.65 and 0.38 against 0.41 (both within two standard errors).
At equal counts and equal length, the rotation of the reporting sources costs 0.38 and 0.26 in behavior and 0.22 and 0.51 in identification (from 1.00 to 0.78 and from 0.93 to 0.42).
In gemma-4 31B the matched-count conditions are as low (0.36 and 0.17), but there the length-matched dense prompt also loses, so length is not excluded for that model.
Its behavior is 0.59 and 0.38, and its identification falls from 0.92 to 0.77 at ten sources (0.93 to 0.93 in Qwen2.5-7B).
A further check rewrites the query line in the history's form, with two sources claiming, and scores the answer by two-choice accuracy, the share of prompts in which the reliable source's value outranks one fixed other source's value (chance 0.5; the follow rate is not readable on these prompts because little probability stays on the claimed values).
In gemma-4 31B the matched-count sparse prompt then ties with the length-matched dense prompt (both 0.78 at five sources, 200 prompts, states not stored), so its sparse disadvantage is explained by the prompt's length and the form of the query line.
In Qwen2.5-7B the same rewrite moves two-choice accuracy by at most 0.06, and keeping the pairs of reporting sources fixed does not recover behavior (0.27 to 0.30), while four reporting sources per step do (0.45), so the fall tracks the number of claims a truth line scores at once (both checks have behavior only, and in this construction the number of claims scored per line cannot be told apart from the number of silent sources per line).

\paragraph{Per-step shuffled order (Section~\ref{sec:res-order}).} Reshuffling the claims at every step, including the query, largely keeps the top-1 and lowers the margin and behavior (the paler series of the sources column in Figure~\ref{fig:res-grid}).
At ten sources identification is 0.86 [0.80, 0.90] against 0.93 in the alphabetical order in Qwen2.5-7B, and 0.81 [0.75, 0.86] against 0.92 in gemma-4 31B.
The margin falls from 0.69, 0.50 and 0.28 to 0.58, 0.33 and 0.15 in Qwen2.5-7B (two, five and ten sources).
Behavior falls from 0.92, 0.65 and 0.41 to 0.64, 0.44 and 0.23 in Qwen2.5-7B, and from 0.99, 0.76 and 0.52 to 0.81, 0.49 and 0.24 in gemma-4 31B (200 prompts).

\paragraph{Patterns 1 to 3: revealed steps, accuracy gap and lag.} Revealing 8 or 4 of the 16 truths lowers behavior to 0.84 and 0.74 with identification at 0.98 or above.
Narrowing the accuracy gap lowers behavior much faster than the ideal reader.
With two sources at 0.6/0.4, identification is 0.80 [0.73, 0.85] in Qwen2.5-7B and 0.82 [0.76, 0.87] in gemma-4 31B, and the margins are in Table~\ref{tab:app-margin}.
With lag, behavior falls from 0.94 to 0.76--0.81 for lags of one to eight steps, with identification at 0.97 or above.
The margin is 0.56--0.67 against 0.71 at lag 0, while the ideal reader's margin is 0.71 at every lag.
Most of this step comes from the form of the query, not from the lag: without lag the query is a new step, with lag it is the withheld truth line of an earlier step.
A lag-0 control asked in the lagged form (Appendix~\ref{app:prompts}), which reveals one truth fewer, gives 0.83, so the lag itself costs 0.02 to 0.07 (standard error about 0.03).
With five sources the same control splits the fall about evenly between the query form (0.57 to 0.42) and the lag (0.42 to 0.25--0.31), but every cell of that split falls below the answer-format bar.
Gemma-4 31B follows the reliable source in 0.91 to 0.98 of prompts at every lag.

\subsection{The route from the evidence to the answer}
\label{app:res-route}

\begin{figure*}[!tp]
\centering
\IfFileExists{figures/res_used.pdf}{\includegraphics[width=\textwidth]{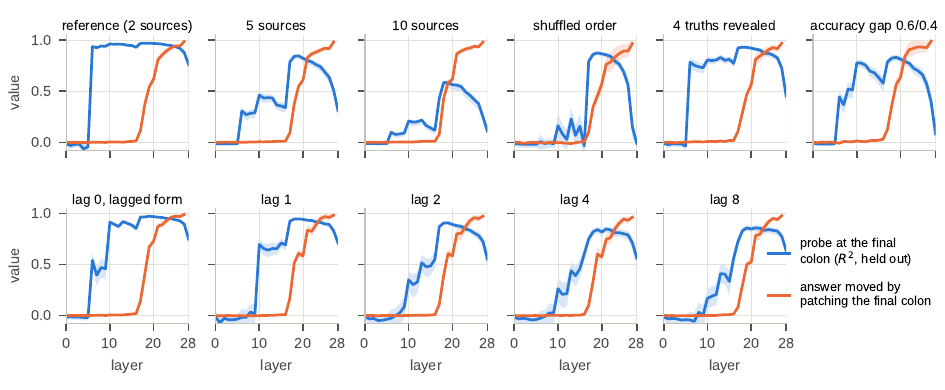}}{%
\fbox{\parbox[c][4cm][c]{0.95\textwidth}{\centering Figure in preparation: per condition, the layer
profile of the probe at the final colon and of the share of the answer moved by patching it.}}}
\caption{Where usefulness is readable at the final colon and where it is used (Qwen2.5-7B, two-level regime, 11 conditions).
In each panel the probe ($R^2$, blue) and the share of the answer moved by patching the state (orange) are drawn over the layers.
The probe's $R^2$ starts to rise anywhere between layer 6 and layer 17 depending on the condition; patching moves the answer only from layer 17 on in every condition.}
\label{fig:app-used}
\end{figure*}

\paragraph{Method.} Patching a state with its own value reproduces the answer's logits bit for bit, and the model follows the reliable source in 0.94 of the two-source mirror-pair prompts (Appendix~\ref{app:generation}; 0.92 on the reference prompts of Table~\ref{tab:grid}).
Pairs are counted only where the two prompts' answers differ enough (39 to 98 of 100 pairs per condition in the layer sweeps; the order comparison of Table~\ref{tab:res-order}, next paragraph, uses 200 pairs).

\paragraph{The order comparison (Table~\ref{tab:res-order}).} Qwen2.5-7B, two sources, 200 pairs patched in both directions, counting the (pair, direction) rows whose two answers differ by at least one unit of log-odds: 396 of 400 under the fixed order, 204 under the per-step shuffled order.
A donor whose reliable source is exchanged moves 0.78--0.86, the ceiling for the donors of the table.

\paragraph{The computation divides into the three stages.} Patching only the claim tokens up to layer 13 moves 0.87 of the answers, the truth values at layer 16 also 0.87, and the final colon moves half of them at layer 19.
At each truth value, whether it matched the step's first or last claim is readable at layer 3 (separability 1.00 in the reference condition).
Of a difference implanted at the truth values at layer 13, only 0.35 survives to layer 16 (the rest disappears in layers 14 to 16), and the answer barely moves (0.07).
Transplanting the 16 truth-value states at layer 16 from a prompt whose themes and values are all different moves the answer as much as from the paired prompt (0.98 against 0.87), while the same transplant from a prompt with the same reliable source leaves it in place ($-0.02$), and the probability on the two candidate values is kept (0.91 to 0.92); with five and ten sources, 0.88 and 0.93 (controls 0.07 and 0.00).
Patching only what the attention heads read from the 16 truth values moves 0.97 of the answer; the heads of layers 17 and later account for 0.93 and those up to layer 16 for 0.03 to 0.04.
Cutting the final colon's attention to the truth values in layers 17 to 21 lowers behavior from 0.93 to 0.73; the cut redistributes attention to other positions, so the history has other paths.
Of about 14 heads that support the answer (false discovery rate 0.10; effects reproduced on prompts not used to select them), three (17.13, 18.15 and 19.23, written layer.head) put 0.81 to 0.99 of their attention on the truth values and act through later layers rather than on the output directly; heads in layers 20 to 26 attend to the values in the query line.
Patching the final colon's state in layers 17 to 22 (the layers tested in that analysis) moves the answer to the source the partner prompt trusts, not to the partner's word, which is fixed only at the last layer.

\paragraph{Usefulness is gathered twice, and only the second gathering is used.} The early copy is carried by two heads of layer 6, 6.18 and 6.19.
Patching the final colon's state at any layer up to 16 moves at most 0.04 of the answers in any condition, and no head of layers 1 to 13 moves more than 0.01 when patched.
In the reference condition the probe's $R^2$ at the final colon is at chance in layers 1 to 5, at 0.93 to 0.97 from layer 6 to layer 25, and falls at the last layers (0.88 at layer 27, 0.76 at layer 28; the classification's separability 1.00, 0.99 and 0.89).
The probe's $R^2$ is 0.94 at layer 6 and 0.97 at layer 19.

\paragraph{The prompt format moves the readable layer, not the used one.} The 11 conditions of Figure~\ref{fig:app-used} are two-level: the reference condition, five and ten sources, the lags 0 (in the lagged query form) to 8, four revealed steps, the 0.6/0.4 gap and the per-step shuffled order.
In all of them the share of the answer moved by patching the final colon rises from about 0.01 at layer 16 to 0.75--0.88 by layer 21 (0.81 in the reference condition, half of the answers at layers 18 to 20) and keeps rising to 0.96--0.99 at the last layer.
With the step label, the layer-6 probe's $R^2$ falls from 0.94 to 0.54 without lag and to $-0.02$ with a lag of one step, while behavior is 0.96 against 0.94 without the label.
With the label, head 6.19 puts 0.66 to 0.76 of its attention on the first token of the prompt, the usual sign that a head reads nothing, and 0.04 to 0.07 on the truth values (0.69 without the label); a label with the same content on every line restores most of it (0.60), so what stops the head is a label that names a particular step.
Rewriting the two heads' output to what they would produce if they attended to the truth values raises the layer-6 probe's $R^2$ from 0.54 to 0.87 and changes behavior by at most 0.01.
Writing the truth line so that it ends as the query does (\texttt{Truth [step 15] wat, value: kom} with the query \texttt{Truth [step 16] hap, value:}) restores the layer-6 probe's $R^2$ as well (0.82, 0.60 and 0.29 at lags 0, 1 and 4).
In none of these formats does behavior improve with the layer-6 probe's $R^2$.
Gemma-4 31B and 26B-A4B show the same movement of the readable layer.

\paragraph{The same layout in gemma-4 31B.} In gemma-4 31B (60 layers) the readable layer moves from 6 to 31 across the same 11 conditions, while the first layer at which half of the answers move is 36 to 41 in all of them, and patching layer 28 moves at most 0.02.
The deciding information moves from the claims to the truth values at layers 28 to 30; heads at layers 36 and 40 put 0.72 to 0.89 of their attention on the history's truth lines and move the answer by 0.02 to 0.12 when patched; heads at layers 42 to 48 attend to the values in the query line and move it by 0.07 to 0.32.
Making the two layer-6 heads attend to the truth values raises the layer-6 probe's $R^2$ from 0.11 to 0.42 with a lag of one step, and behavior does not change.
One difference is that the truth values carry 0.60 to 0.63 of the deciding information in gemma-4 31B, against 0.78 to 0.87 in Qwen2.5-7B.
Gemma-4 31B shows the same switch as Qwen2.5-7B (Table~\ref{tab:res-order}; two sources, 200 pairs patched in both directions, 396 of 400 (pair, direction) rows counted under the fixed order, 166 under the per-step shuffled order).
At the final colon (layer 42) a by-place donor moves 0.64 of what the paired donor moves under the fixed order and a by-letter donor 0.24; in the per-step shuffled order a by-letter donor moves 0.45--0.58 and a by-place donor 0.17--0.29, against 0.87 for the paired donor and 0.08 for a donor with new query words.
At the truth values (layer 35) the by-place donor moves 0.88 of the paired donor's effect under the fixed order and the by-letter donor 0.11; in the shuffled order the by-letter donor moves 0.36 and the by-place donor 0.16, against 0.48 for the paired donor and 0.28 for an unrelated prompt.

\subsection{The number of sources}
\label{app:res-sources}

\begin{figure}[!tp]
\centering
\IfFileExists{figures/res_boost.pdf}{\includegraphics[width=\columnwidth]{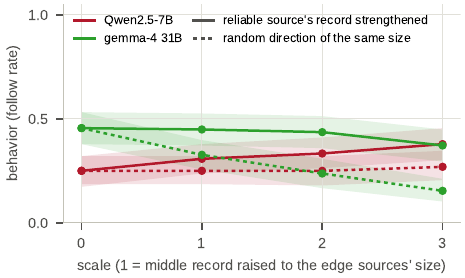}}{%
\fbox{\parbox[c][3cm][c]{0.92\columnwidth}{\centering Figure in preparation: the follow rate when the middle reliable source's record is strengthened, in both models, with the random-direction control.}}}
\caption{What strengthening the record does.
Share of prompts following a reliable source in the middle of the line, when the record of its matches at the history truth values is strengthened to the edge sources' size (1$\times$) and beyond, in Qwen2.5-7B and gemma-4 31B, with a random direction of the same size as control.}
\label{fig:app-sources}
\end{figure}

\paragraph{Prerequisite.} The ten-source condition falls short of the answer-format bar, but the model can still answer with a value of the line: when the final \texttt{Truth:} is replaced by a source's letter, it copies that source's value in 0.74 to 0.87 of prompts.

\begin{table}[!t]
\centering\scriptsize
\setlength{\tabcolsep}{3pt}
\begin{tabular*}{\columnwidth}{@{\extracolsep{\fill}}lccc@{}}
\toprule
Reliable source ($n$) & Top-1 & Margin & Behavior \\
\midrule
\multicolumn{4}{l}{\emph{Qwen2.5-7B}} \\
at an end (44) & 1.00 & 0.47 & 0.82 [0.70, 0.93] \\
in the middle (156) & 0.92 [0.87, 0.96] & 0.21 & \textbf{0.25} [0.18, 0.32] \\
all (200) & 0.94 & 0.29 & 0.38 [0.31, 0.45] \\
\addlinespace[2pt]
\multicolumn{4}{l}{\emph{gemma-4 31B}} \\
at an end (44) & 1.00 & 0.49 & 0.91 [0.82, 0.98] \\
in the middle (156) & 0.93 [0.89, 0.97] & 0.28 & \textbf{0.46} [0.38, 0.53] \\
all (200) & 0.95 & 0.32 & 0.56 [0.49, 0.63] \\
\bottomrule
\end{tabular*}
\caption{Ten sources, fixed order, split by the reliable source's place in the claims line (the 200 prompts whose states were captured).
Top-1 is the arg-max of the regression's estimates.
The all rows differ slightly from Figure~\ref{fig:res-grid}.
Bold: behavior for a middle reliable source.}
\label{tab:res-place}
\end{table}

\paragraph{The fall is a fall for sources in the middle of the line.} At ten sources the follow rate is 0.82 when the reliable source is first or last and 0.25 when it is one of the eight in between.
With one random order per prompt, used in every line (the random-fixed order of Section~\ref{sec:res-order}; Figure~\ref{fig:res-place}), it is 0.81 [0.73, 0.89] at the edges and 0.44 [0.39, 0.50] in the middle (400 prompts), and 0.44 for the letters A or J against 0.53 for B to I, wherever they stand.
By place the curve is U-shaped with a slightly stronger start (first 0.83, last 0.79, places 4 to 9 between 0.30 and 0.47).
In the alphabetical condition the seventh source (G) is followed in none of 24 prompts, but in the random order the seventh place gives 0.47, so this is a preference for the letter.
Middle places are 3 of 5 and 8 of 10, and a middle reliable source is followed in 0.63 of prompts at five sources and 0.44 at ten (random order).
Gemma-4 31B gives 0.91 at the edges and 0.46 in the middle in the alphabetical order (0.98 and 0.48 in the random order), and gemma-4 26B-A4B 1.00 and 0.43.
In Table~\ref{tab:res-place}, identification is the arg-max of the regression's estimates; the classifier of Section~\ref{sec:capabilities} gives 0.93 (Qwen2.5-7B) and 0.92 (gemma-4 31B) on the same 200 prompts, and behavior on all 400 prompts of the condition is 0.41 and 0.52.

\paragraph{The route is the same; the amount is smaller.} For pairs of two middle sources, patching the claims up to layer 13 moves 0.89 of the answers and the truth values at layer 16 moves 0.74, and half move at the final colon at layer 19, as for pairs that include an edge source and as with two sources (38 edge pairs, 42 middle pairs).
The history changes the log-odds between the two candidate answers by 4.34 when one exchanged source is at an edge, by 1.56 when both are in the middle, and by 3.66 with two sources.
In gemma-4 31B half of the answers move at layers 40 to 41 for both kinds of pair.

\paragraph{Within-step aggregation is weaker for middle sources.} The record's size is the distance between the mean states of matched and unmatched steps, divided by the typical spread of the state: 0.19 for middle and 0.31 for edge sources at layer 16.
Summed over the 16 steps, it explains the source's reliability at 0.80 against 0.99, and at layers 3 to 10 at 0.30 to 0.44 against 0.92 to 0.97.
Prompts in which the read source is the reliable one were left out, since there the prompt-level cue alone gives the answer.
The three gathering heads put 0.81 to 0.99 of their attention on the truth values with two sources and 0.89 to 0.99 with ten.
In gemma-4 31B the middle sources' record is 0.5 to 0.8 times the edge sources', at the truth values, in the gathering heads and at the final colon.
In Figure~\ref{fig:res-mech}, the probe's $R^2$ is 0.97 (edge) and 0.67 (middle) at the truth values (a probe on the mean truth-value state at layer 16, not the sum over the 16 steps read above) and 0.92 and 0.50 at the final colon.

\paragraph{A position effect within each step.} With each claim on its own line, and the records and the query unchanged, the match with a middle source is still read at 0.77 at layer 3 (0.77--0.85 with all claims on one line; an edge source's at 0.95--1.00), and the final colon reads the middle sources at 0.10 at layer 10.
The bias follows the place in the step's list of claims, not the line.

\paragraph{Strengthening the record recovers part of the behavior in Qwen2.5-7B, none in gemma-4 31B.} The steering (Figure~\ref{fig:app-sources}) was applied to the 156 prompts whose reliable source is in the middle, at layer 16 of every history truth value in Qwen2.5-7B, by the amount that brings the middle source's difference between matched and unmatched steps to the edge sources' (the 0.19 and 0.31 above), along a direction computed from other prompts.
Behavior rose from 0.25 to 0.31, and to 0.33 and 0.38 at two and three times the amount.
Because the same prompts are measured before and after, the differences are paired: $+0.06$ [$+0.03$, $+0.10$] at one time the amount (9 of the 117 wrong answers corrected, none of the 39 right ones broken; exact McNemar $p = 0.004$), $+0.08$ [$+0.03$, $+0.13$] at two times (15 corrected, 2 broken) and $+0.13$ [$+0.07$, $+0.19$] at three times (21 corrected, 1 broken; $p < 0.001$); intervals are 2000 bootstrap resamples of prompts.
On an unreliable middle source the model answers with that source less (0.12 to 0.10, and 0.06 at three times); a random direction of the same size leaves behavior at 0.25 (0.27 at three times; paired differences within $\pm 0.02$).
In gemma-4 31B, at layers 35 and 33, behavior goes from 0.455 to 0.449, 0.436 and 0.372 at layer 35 (paired $-0.006$ [$-0.032$, $+0.013$], $-0.019$ and $-0.083$ [$-0.135$, $-0.038$]; at three times 14 right answers broken and 1 corrected), while a random direction of the same size lowers it to 0.327, 0.237 and 0.154.

\paragraph{Why strengthening the record recovers only part.} What the steering does not supply is the amount: a middle reliable source starts a median 0.84 below its strongest rival in log-probability, and equalizing the record size adds 0.19.

\paragraph{The final colon holds reliability by place; copying is not the cause.} In the random-order condition, a probe at layer 19 that lists the sources by place identifies an edge reliable source in 1.00 of prompts and a middle one in 0.68; by letter, in 0.41 and 0.78.
The final colon holds an edge reliable source by its place and a middle one by its letter at least as well as by its place: the place code is sharp at the edges and blurred in the middle.
Copying is not the cause: with the final \texttt{Truth:} replaced by a letter, the model copies middle sources' values as often as edge sources' (0.82 and 0.75 in the random order).

\subsection{Limits of the findings}
\label{app:res-limits}

\paragraph{The number of sources.} The copy stage was tested only with a query that names a letter; the actual query may select the value through the place code, whose copying we did not measure.
The record was enlarged only at the truth values and at one layer at a time (layer 16 in Qwen2.5-7B; layers 35 and 33 in gemma-4 31B), along a direction built from steps in which an unreliable source happened to match; its cosine to a direction built from reliable sources is lower for middle sources (0.43 to 0.65 against 0.79 to 0.83), and the direction built from reliable sources has not been tried.
Why gemma-4 31B does not respond is open: its truth values carry less of the deciding information, the edge-to-middle difference is smaller at the layer we changed, and the direction may differ from the one the later heads read.
The small record may come from repeated values or from a coarse code for place; we did not manipulate the place code directly.
The place splits rest on 13 to 32 prompts per place in the alphabetical condition and 29 to 47 in the random order, and Qwen2.5-7B's ten-source conditions lie below the answer-format bar.

\end{document}